\documentclass[10pt,twocolumn,letterpaper]{article}
\usepackage{cvpr}
\usepackage[T1]{fontenc}
\usepackage{amsmath,amssymb}
\usepackage{graphicx}
\usepackage{booktabs}
\definecolor{rankred}{HTML}{C92323}
\definecolor{rankblue}{HTML}{2457BF}
\newcommand{\rankbest}[1]{\textcolor{rankred}{\textbf{#1}}}
\newcommand{\ranksecond}[1]{\textcolor{rankblue}{\underline{#1}}}
\newcommand{\method}{Looped Conditioning}
\newcommand{\sg}{\operatorname{sg}}
\newcommand{\LN}{\operatorname{LN}}
\newcommand{\MHA}{\operatorname{MHA}}

\definecolor{cvprblue}{rgb}{0.21,0.49,0.74}
\usepackage[pagebackref,breaklinks,colorlinks,allcolors=cvprblue]{hyperref}
\def\confName{CVPR}
\def\confYear{2027}
\title{Looped Conditioning for Generative Image Restoration}
\author{Tongtong Cheng$^{1}$ \quad
Xiaoxu Chen$^{2}$ \quad
Kai Li$^{2}$ \quad
Chunwei Tian\\
$^{1}$The Chinese University of Hong Kong, Shenzhen\\
$^{2}$Alibaba Group\\}
\makeatletter
\g@addto@macro\@maketitle{\noindent\begin{minipage}{\textwidth}
\centering
\captionsetup{type=figure}
\includegraphics[width=\linewidth]{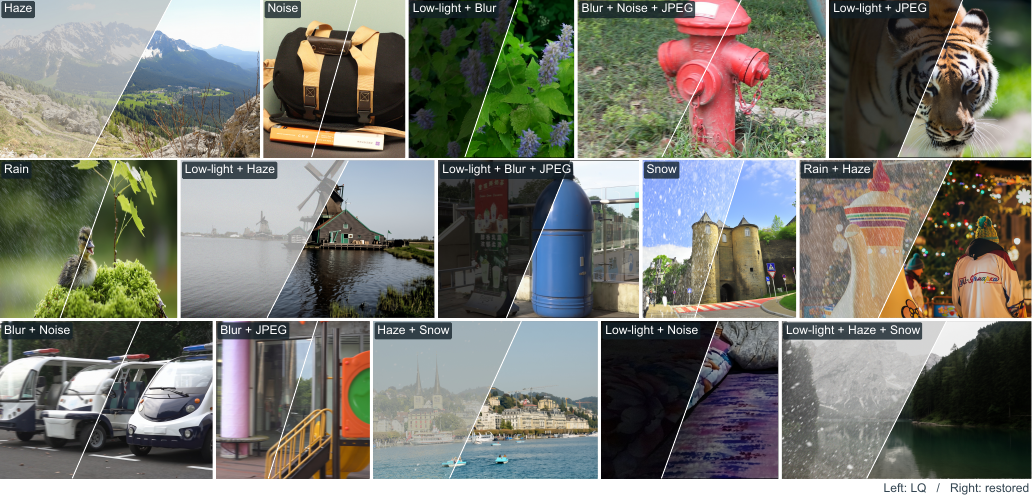}
\caption{\textbf{Restoration across single and composite degradations.}
Each tile shows the degraded input (left of the diagonal) and our
restored output (right), with the degradation type at upper left.
Eleven of the 15 examples contain composite
degradations. All use the same 50k checkpoint (8 sampling steps, $K=2$)
and identical paired crops. These selected examples illustrate
restoration behavior rather than dataset-average performance.
Zoom in for best view.}
\label{fig:restoration-showcase}
\end{minipage}\par\vspace{8pt}
}
\makeatother

\begin{document}
\maketitle
\begin{abstract}
Strong multimodal generative models provide rich visual knowledge, but task adaptation requires turning that knowledge into effective task control. All-in-one image restoration makes this challenge concrete: diverse degradations must be removed while the underlying scene is preserved. We approach adaptation as learning a task interface to a frozen generator. Looped Conditioning repeatedly integrates vision--language evidence into a compact state through a shared block, then maps the refined state to residual features at native text-conditioning positions. This separates the computation used to construct a condition from the generator's sampling schedule. The resulting 11.60M-parameter interface is trained with dual-exit anchored flow supervision while the pretrained encoder, diffusion transformer, and autoencoder remain frozen. It retains the native sequence layout and image-token path and requires one eight-step sampling trajectory per image or tile. Evaluation on 3000 image pairs from three public benchmarks demonstrates effective restoration across diverse degradations, with strong reference-based perceptual results on FoundIR and GGT-100K. These results support recurrent condition processing as a practical task interface for frozen multimodal generators.
\end{abstract}

\section{Introduction}
All-in-one image restoration seeks to recover clean images from diverse and potentially co-occurring degradations using a single model. The central challenge is selective correction: removing corruption while preserving scene structure, fine detail, and already-clean content. Large multimodal generative models offer visual representations and image priors for this task~\cite{wu2025qwenimage,yang2026realrestorer}. Effective adaptation must translate these pretrained capabilities into restoration conditions that respond to each degraded input.

Conditioning interfaces provide a way to adapt pretrained models while keeping their weights frozen. Learned queries bridge frozen multimodal representations~\cite{li2023blip2}, while adapters introduce task control into pretrained generators~\cite{mou2024t2iadapter,deng2025fluxir}. For restoration, input-dependent prompts and feature-based instructions encode degradation information~\cite{potlapalli2023promptir,ai2024mperceiver,wang2025diffres}. These approaches motivate a complementary design question: how much task-specific processing should occur between observing a degraded image and supplying its condition to a frozen generator?

We study condition construction as a separate stage of restoration computation. Recognizing a degradation alone does not specify how the generator should reconstruct the underlying scene. A task interface must integrate degradation evidence with image content and express the result through the generator's conditioning pathway. Our design performs this integration recurrently in a compact latent state. Reusing a shared update block increases condition-processing depth with nearly constant parameter count, while leaving the native denoising schedule unchanged.

\begin{figure}[t]
\centering
\includegraphics[width=\linewidth]{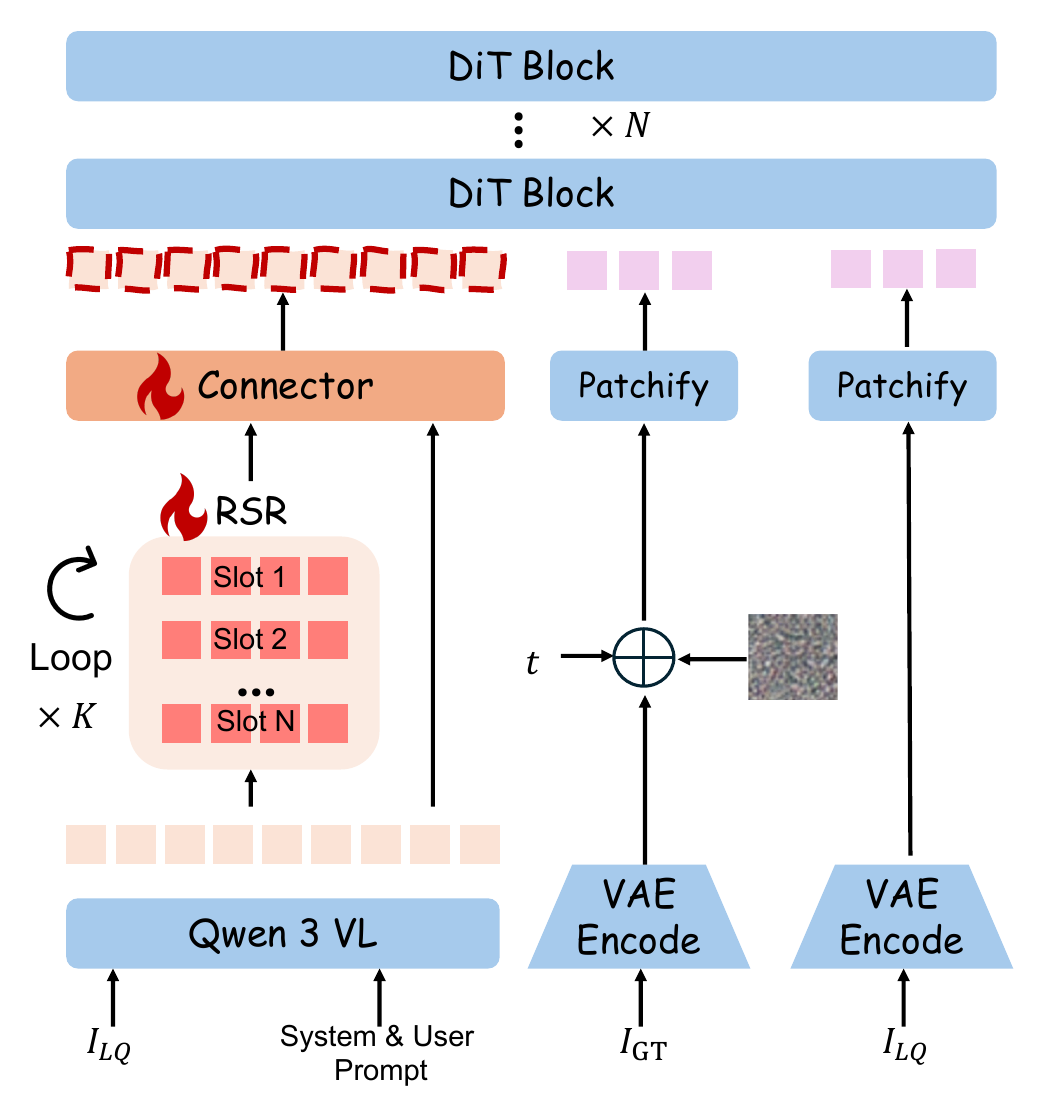}
\caption{\textbf{Overview of \method{}.} A frozen vision--language encoder supplies image--prompt observations to a trainable slot module. A shared block repeatedly updates the slots, and the Connector maps the selected exit to a residual at the native text-conditioning positions; Fig.~\ref{fig:loop-connector} details this interface. The input-image VAE branch provides spatial conditioning. The target-image VAE branch and noise addition illustrate training latent construction; inference starts from the native target noise and requires no clean target. Flame icons mark the trainable slot module and Connector. The VL encoder, VAE, and DiT remain frozen. The conditioning loop precedes one complete native sampling trajectory.}
\label{fig:architecture}
\end{figure}

We introduce \method{}, a recurrent task interface for frozen multimodal generators (Fig.~\ref{fig:architecture}). A compact set of latent slots repeatedly reads fixed image--prompt observations through shared attention and feed-forward layers. The evolving slots accumulate input-dependent information across updates. A Connector maps their final state to a masked residual at native text-conditioning positions. This preserves the original sequence layout and image-token path, with zero initialization recovering the original conditioning features. The complete interface contains 11.60M trainable parameters; the vision--language encoder, diffusion transformer, and autoencoder remain frozen.

The main model uses two condition updates trained with dual-exit anchored flow supervision through the frozen generator. At inference, the final condition is reused throughout one eight-step Turbo sampling trajectory per image or tile. Evaluation covers 3000 pairs from FoundIR, GGT-100K, and CDD-11, with CDD-11 reserved for evaluation. Component studies examine depth, sharing, and supervision, separating their quality and computation trade-offs.

Our contributions are threefold:
\begin{itemize}
\item \textbf{Recurrent condition processing.} We introduce shared slot updates that integrate fixed multimodal observations before generation, separating conditioning depth from the number of native denoising steps.
\item \textbf{Compact adaptation through the native interface.} We design an 11.60M-parameter slot--Connector interface that injects masked condition residuals while preserving the pretrained weights, native sequence layout, and image-token path.
\item \textbf{Restoration performance and component analysis.} Our model achieves the lowest overall LPIPS and DISTS on FoundIR and GGT-100K among the evaluated methods with complete-dataset coverage. Component studies characterize how conditioning depth, weight sharing, and supervision affect restoration quality across datasets.
\end{itemize}

\section{Related Work}
\paragraph{Adaptation and pretrained capability.}
Fine-tuning can distort pretrained features~\cite{kumar2022distort}; WiSE-FT combines pretrained and fine-tuned weights to improve robustness~\cite{wortsman2022wisefT}, which can benefit transfer~\cite{salman2020robusttransfer}. ControlNet and T2I-Adapter instead add learned control to frozen diffusion models~\cite{zhang2023controlnet,mou2024t2iadapter}. We develop recurrent task processing within such a frozen interface.

\paragraph{Latent queries and frozen multimodal interfaces.}
Perceiver IO uses latent representations and query-based decoding~\cite{jaegle2022perceiver}; BLIP-2 connects frozen image encoders and language models through learned queries~\cite{li2023blip2}. Our slots repeatedly read frozen observations through shared weights, then supply residuals queried by native condition positions.

\paragraph{Conditioning for image restoration.}
Unified diffusion frameworks inject spatial and auxiliary restoration conditions~\cite{zhang2023unified}. PromptIR learns input-dependent prompts~\cite{potlapalli2023promptir}, and MPerceiver adjusts visual and textual prompts using degradation predictions~\cite{ai2024mperceiver}. DiffRes uses feature-difference instructions~\cite{wang2025diffres}; Diff-Plugin combines task prompts and spatial features~\cite{liu2024diffplugin}. OSEDiff applies LoRA~\cite{wu2024osediff}, while FluxIR controls a frozen 12B FLUX backbone with an adapter~\cite{deng2025fluxir}. FoundIR and FoundIR-v2 study restoration data scale and mixtures~\cite{li2025foundir,chen2026foundirv2}; RealRestorer fine-tunes large image-editing models~\cite{yang2026realrestorer}. Our focus is shared recurrent computation before condition injection.

\paragraph{Recurrent computation and iterative restoration.}
DiffIR estimates compact restoration priors~\cite{xia2023diffir}; LD-RPS refines posterior samples~\cite{li2025ldrps}, and Restore, Assess, Repeat couples restoration with quality assessment~\cite{chen2026rar}. Recurrent Interface Networks process latent tokens recurrently~\cite{jabri2023rin}, while dynamic prompting updates visual conditions~\cite{li2024dynamicprompt}. Our shared block refines a slot state over fixed observations before one native sampling trajectory, separating conditioning depth from the denoising schedule.

\section{Method}
\label{sec:method}
\method{} learns a conditioning interface for a frozen generator (Fig.~\ref{fig:architecture}). A shared block refines slots over fixed observations, and a Connector writes their state into native conditioning positions. Training uses paired clean references; inference requires only the degraded image and prompt. The main model uses two condition updates and eight Turbo denoising steps.

\begin{figure}[t]
\centering
\includegraphics[width=\linewidth]{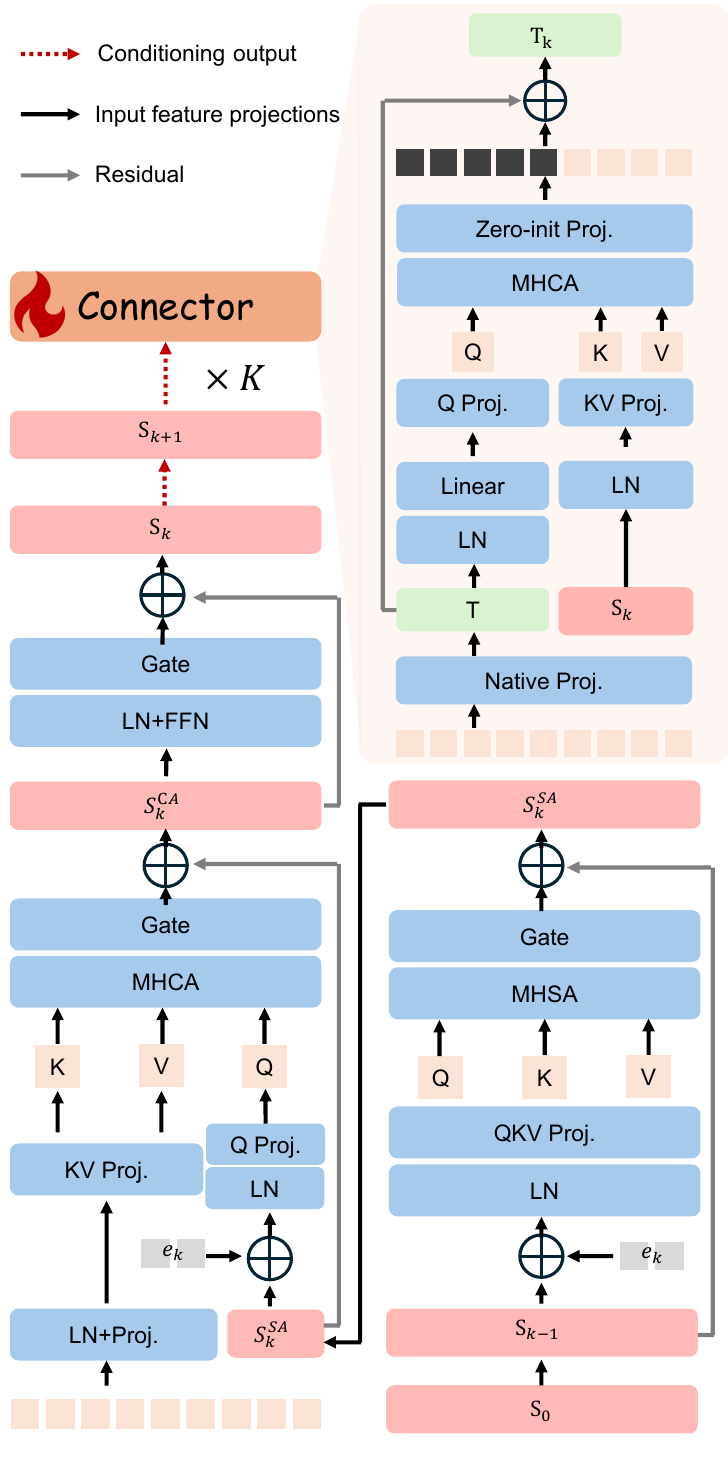}
\caption{\textbf{Shared conditioning block and Connector.} Slots read fixed observations through gated self-attention, cross-attention, and an FFN. Native features query the resulting slots to obtain a masked residual. Native Proj. is frozen; the slot module and Connector are trainable.}
\label{fig:loop-connector}
\end{figure}

\subsection{Frozen observations and recurrent state}
For a degraded image $x$ and prompt $p$, the frozen encoder produces $H\in\mathbb{R}^{B\times N\times4096}$. Its native projection gives $T=\operatorname{txt\_in}(H)$, also of width 4096. A trainable projection forms
\begin{equation}
O=W_o\LN(H)+b_o\in\mathbb{R}^{B\times N\times512}.
\end{equation}
A learned $S_0\in\mathbb{R}^{64\times512}$ is broadcast across the batch and reset for each input. It becomes input-dependent through recurrent attention to $O$:
\begin{equation}
S_k=F_\phi(S_{k-1},O,e_k),\quad k=1,\ldots,K.
\label{eq:looped-conditioning}
\end{equation}
The block parameters $\phi$ are shared; learned embeddings $e_k$ distinguish the updates. Each update comprises
\begin{align}
\label{eq:slot-update}
Q_s&=\LN_s(S_{k-1}+e_k),\\
U_k&=S_{k-1}+g_s\MHA_s(Q_s,Q_s,Q_s),\\
Q_c&=\LN_c(U_k+e_k),\\
V_k&=U_k+g_c\MHA_c(Q_c,O,O),\\
S_k&=V_k+g_f\operatorname{FFN}(\LN_f(V_k)).
\end{align}
Self-attention exchanges information among slots, cross-attention reads observations, and the FFN transforms the state. State-dependent queries let successive updates attend differently to the same observations despite sharing block weights.

Attention uses eight heads, and the GELU FFN has widths $512\rightarrow2048\rightarrow512$. Scalar gates $g_j=\tanh(a_j)$ start at 0.1. Invalid observations are masked. Both $H$ and $O$ remain fixed within each unrolling; the observation projection remains trainable across optimizer updates. No restored image is fed back to the encoder. Slots have no assigned degradation categories.

\subsection{Connector in the native text layout}
\label{sec:connector}
The Connector uses native positions as queries and slots as keys and values. Each position reads a different combination of the shared state without appending tokens:
\begin{align}
\label{eq:connector}
Q_T&=W_q\LN_q(T)+b_q,\\
A_k&=\MHA_a(Q_T,\LN_a(S_k),\LN_a(S_k)),\\
\Delta_k&=M\odot(W_{\rm out}A_k+b_{\rm out}),\\
T_k&=T+\Delta_k.
\end{align}
Here $Q_T,A_k$ have width 512, and the output projection returns to width 4096. The mask $M$ permits residuals only at valid non-image positions. Thus the native sequence length and image-token path are retained. Zero initialization of $W_{\rm out},b_{\rm out}$ gives $T_k=T$ initially. This localizes adaptation to a condition residual without replacing the native features or modifying pretrained weights. The full task interface has 11.60M trainable parameters; the encoder, DiT, and VAE remain frozen. Appendix~\ref{sec:implementation-details} gives the parameter breakdown and implementation details.

\subsection{Dual-exit anchored flow supervision}
\label{sec:objective}
Let $f_\theta$ denote the frozen DiT, with $x$ indicating native degraded-image conditioning and $z^*$ the detached clean target latent. The first exit uses a linear flow-matching path~\cite{lipman2023flow}. For Gaussian noise $\epsilon_1$ and uniform $\sigma_1\in[10^{-4},1-10^{-4}]$, we construct
\begin{align}
z_1&=(1-\sigma_1)z^*+\sigma_1\epsilon_1,\\
v_1&=f_\theta(z_1,\sigma_1;x,T_1),\quad u_1=\epsilon_1-z^*.
\end{align}
Its detached clean estimate $\hat z_1=\sg(z_1-\sigma_1v_1)$ supplies the second training state. With independent $\epsilon_2$ and $\sigma_2\sim\mathcal{U}[0.1,1-10^{-4})$,
\begin{align}
z_2&=(1-\sigma_2)\hat z_1+\sigma_2\epsilon_2,\\
v_2&=f_\theta(z_2,\sigma_2;x,T_2),\quad
u_2=(z_2-z^*)/\sigma_2,\\
\mathcal{L}&=\tfrac12\operatorname{MSE}(v_1,u_1)+\tfrac12\operatorname{MSE}(v_2,u_2).
\end{align}
The target retains the clean endpoint, $z_2-\sigma_2u_2=z^*$, with
\begin{equation}
u_2=\epsilon_2-\hat z_1+\frac{\hat z_1-z^*}{\sigma_2}.
\label{eq:anchor-correction}
\end{equation}
The final term corrects the first estimate's endpoint error; the lower bound on $\sigma_2$ limits amplification near zero.

The latent transition is detached, but gradients pass through the frozen DiT to its conditions and through $S_2$ to $S_1$. Both equally weighted losses train the shared interface; inference uses only the final condition with the native sampler.

\subsection{Inference and computation}
Inference uses the trained depth $K$, with learned step embeddings $e_1,\ldots,e_K$. Extending beyond $K$ requires an embedding extension rule that the current formulation does not specify.

One adapter call computes $S_1,S_2$ and $\Delta_2$ for the image--prompt pair. The resulting condition is reused throughout one eight-step Turbo trajectory with KV caching disabled. The recurrence is not repeated at each denoising step, and intermediate exits do not generate separate images. Tiled inputs use one trajectory per tile before assembly.

For $m$ slots, $N$ observations, and width $d$, attention mixing costs $\mathcal{O}(m^2d+Nmd)$ per update; each Connector readout adds $\mathcal{O}(Nmd)$. Weight sharing turns a compact parameter budget into deeper conditioning computation: the 11.60M adapter repeatedly refines an input-dependent state without duplicating update weights or adding native denoising steps. At $K=2$, sharing saves 26.6\% of adapter parameters relative to duplicating the update block (15.81M). Section~\ref{sec:loop-quality-cost} reports end-to-end latency, including generator execution and condition computation.

\section{Experiments}
\label{sec:experiments}
\begin{figure*}[!tp]
\centering
\includegraphics[width=\textwidth]{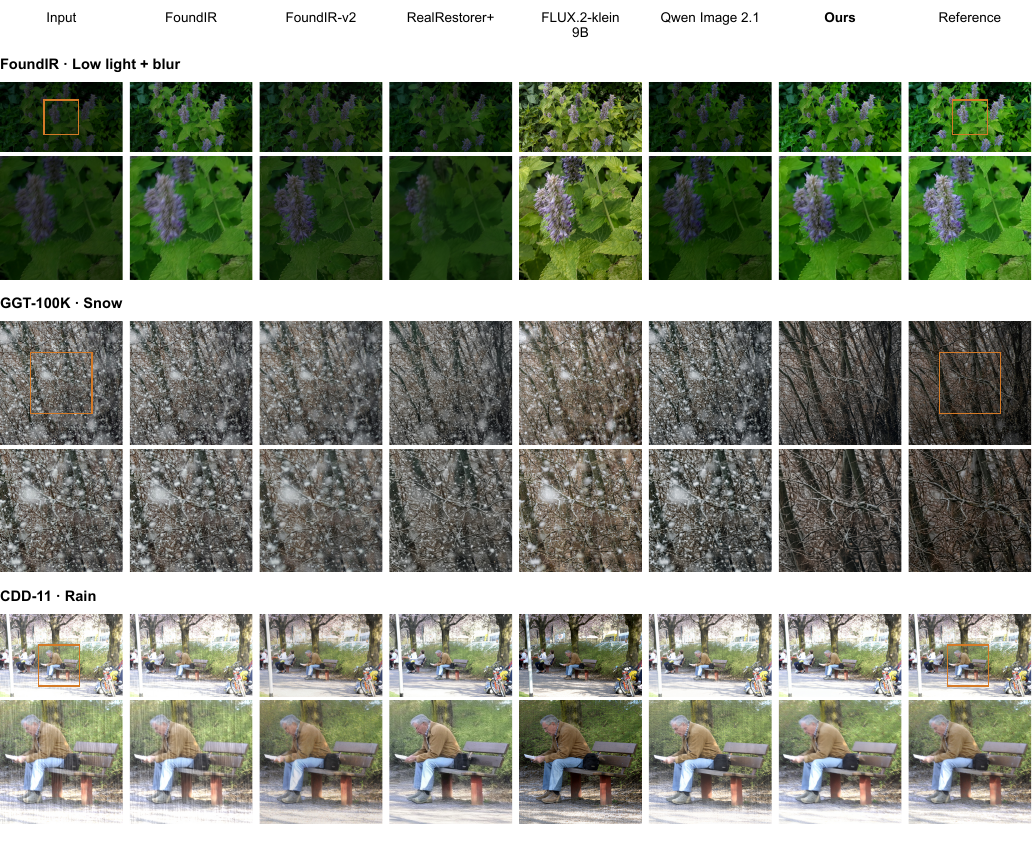}
\caption{\textbf{Low light and blur, snow, and rain restoration.} Full frames and matched crops show recovered flower detail, removal of snow from branches, and rain removal around the park bench. These are selected successful cases; all methods use identical crop coordinates without appearance adjustment. Appendix~\ref{sec:qualitative-api} provides additional image-editing comparisons.}
\label{fig:qualitative-api-main}
\end{figure*}

\begin{table*}[!tp]
\centering
\caption{\textbf{Category-wise restoration results on FoundIR.} 1500 pairs, 20 categories. \rankbest{Red bold} and \ranksecond{blue underline} mark the best and second-best values across all methods shown; ties share rank. All shown checkpoints cover the full dataset.  B: blur; N: noise; J: JPEG; H: haze; R: rain; RD: raindrop; L: low-light; NR: NightRain.}
\label{tab:three-set-foundir}
\label{tab:three-set-main}
\fontsize{10}{11}\selectfont
\setlength{\tabcolsep}{1pt}
\renewcommand{\arraystretch}{1.02}
\resizebox{\textwidth}{!}{%
\begin{tabular*}{1.6\textwidth}{@{\extracolsep{\fill}}lc*{21}{c}}
\toprule
Method & Metric & B & N & J & H & R & RD & L & B+N & B+J & N+J & R+H & L+H & NR & L+B & L+N & L+J & B+N+J & L+B+N & L+B+J & L+N+J & Overall \\
 & $n$ & 150 & 100 & 50 & 200 & 100 & 100 & 50 & 50 & 50 & 50 & 50 & 100 & 50 & 100 & 50 & 50 & 50 & 50 & 50 & 50 & 1500 \\
\midrule
FoundIR~\cite{li2025foundir} & PSNR$\uparrow$ & \rankbest{25.85} & \rankbest{39.72} & \rankbest{33.98} & 17.73 & \rankbest{34.27} & \rankbest{29.74} & 13.52 & \ranksecond{23.88} & \rankbest{29.42} & \rankbest{40.41} & 16.32 & 18.16 & \rankbest{33.97} & \ranksecond{19.28} & 13.89 & \ranksecond{18.82} & \rankbest{27.93} & \ranksecond{18.78} & \ranksecond{19.51} & \ranksecond{21.31} & \rankbest{24.75} \\
 & LPIPS$\downarrow$ & \ranksecond{0.1738} & \rankbest{0.0650} & \rankbest{0.0690} & 0.2279 & \rankbest{0.0795} & \rankbest{0.1022} & 0.2886 & 0.2397 & \rankbest{0.1516} & \rankbest{0.0317} & \ranksecond{0.2955} & \ranksecond{0.2667} & \ranksecond{0.2152} & \ranksecond{0.2349} & 0.4615 & \ranksecond{0.1517} & \rankbest{0.1563} & \ranksecond{0.2283} & \ranksecond{0.2169} & \ranksecond{0.0845} & \ranksecond{0.1840} \\
 & DISTS$\downarrow$ & \ranksecond{0.0857} & 0.0729 & \ranksecond{0.0549} & 0.1425 & \rankbest{0.0358} & \rankbest{0.0476} & 0.1938 & 0.1315 & 0.0952 & \ranksecond{0.0237} & \ranksecond{0.1702} & 0.1545 & 0.1807 & 0.1454 & 0.2716 & \ranksecond{0.1085} & 0.0921 & 0.1260 & 0.1422 & \ranksecond{0.0674} & \ranksecond{0.1132} \\
\midrule
FoundIR-v2~\cite{chen2026foundirv2} & PSNR$\uparrow$ & \ranksecond{23.80} & 32.57 & 25.40 & \ranksecond{19.58} & 24.95 & 23.40 & \rankbest{18.03} & \rankbest{24.24} & \ranksecond{21.61} & 29.21 & 15.58 & 16.69 & 21.67 & 11.94 & \ranksecond{14.82} & 15.78 & \ranksecond{21.61} & 12.27 & 10.15 & 16.76 & 20.53 \\
 & LPIPS$\downarrow$ & \rankbest{0.1709} & \ranksecond{0.0801} & 0.1112 & \ranksecond{0.2065} & 0.2087 & 0.2343 & \rankbest{0.2037} & \rankbest{0.1619} & \ranksecond{0.1814} & 0.0655 & 0.3731 & 0.3048 & 0.3082 & 0.3562 & \rankbest{0.3424} & 0.2211 & 0.1721 & 0.2853 & 0.3573 & 0.1338 & 0.2208 \\
 & DISTS$\downarrow$ & \rankbest{0.0749} & \rankbest{0.0547} & 0.0628 & \ranksecond{0.1030} & 0.0887 & 0.1046 & \rankbest{0.1020} & \rankbest{0.0688} & \rankbest{0.0716} & 0.0341 & 0.2367 & 0.1685 & \ranksecond{0.1731} & 0.2192 & \ranksecond{0.1535} & 0.1303 & \ranksecond{0.0730} & 0.1757 & 0.2113 & 0.0869 & 0.1163 \\
\midrule
RealRestorer~\cite{yang2026realrestorer} & PSNR$\uparrow$ & 20.27 & 28.56 & 20.56 & 16.05 & 24.84 & 25.13 & 6.83 & 21.47 & 21.07 & 24.38 & 16.22 & 9.85 & 28.46 & 10.72 & 7.88 & 8.33 & 21.08 & 9.77 & 9.18 & 8.51 & 17.57 \\
 & LPIPS$\downarrow$ & 0.2691 & 0.1186 & 0.1960 & 0.3456 & 0.2579 & 0.2030 & 0.7573 & 0.2568 & 0.2479 & 0.1430 & 0.4017 & 0.8598 & 0.2424 & 0.5263 & 0.6990 & 0.5833 & 0.2378 & 0.5359 & 0.4926 & 0.4126 & 0.3776 \\
 & DISTS$\downarrow$ & 0.1236 & 0.1060 & 0.1036 & 0.2003 & 0.0903 & 0.0872 & 0.5765 & 0.1245 & 0.1169 & 0.0723 & 0.2142 & 0.5982 & 0.2362 & 0.3568 & 0.4779 & 0.4191 & 0.1110 & 0.3624 & 0.3404 & 0.3177 & 0.2374 \\
\midrule
FLUX.2-klein-9B~\cite{bfl2025flux2} & PSNR$\uparrow$ & 16.83 & 18.10 & 21.33 & 17.59 & 21.52 & 22.11 & \ranksecond{15.95} & 16.93 & 17.23 & 20.47 & \ranksecond{16.50} & \ranksecond{18.60} & 16.65 & 17.00 & \rankbest{17.05} & 18.48 & 17.26 & 16.46 & 16.10 & 19.92 & 18.19 \\
 & LPIPS$\downarrow$ & 0.2815 & 0.2459 & 0.1286 & 0.2193 & 0.3063 & 0.1776 & 0.2758 & 0.2675 & 0.2397 & 0.1690 & 0.3679 & 0.2722 & 0.4467 & 0.3155 & \ranksecond{0.3506} & 0.2286 & 0.2357 & 0.2753 & 0.2695 & 0.1934 & 0.2602 \\
 & DISTS$\downarrow$ & 0.1068 & 0.1538 & 0.0701 & 0.1092 & 0.1496 & 0.0882 & \ranksecond{0.1312} & 0.1010 & 0.1033 & 0.1046 & 0.1753 & \ranksecond{0.1230} & 0.2687 & \ranksecond{0.1333} & \rankbest{0.1223} & 0.1191 & 0.1179 & \ranksecond{0.1181} & \ranksecond{0.1143} & 0.1138 & 0.1237 \\
\midrule
Qwen Image 2.1~\cite{wu2025qwenimage} & PSNR$\uparrow$ & 20.25 & 22.79 & 23.06 & 16.68 & 22.63 & 24.12 & 11.33 & 21.45 & 20.92 & 25.33 & 15.78 & 13.19 & 26.44 & 12.21 & 9.77 & 13.53 & 20.62 & 12.30 & 10.82 & 17.23 & 18.20 \\
 & LPIPS$\downarrow$ & 0.2342 & 0.1209 & 0.1235 & 0.2810 & 0.3284 & 0.2083 & 0.3480 & 0.2250 & 0.1924 & 0.0901 & 0.3885 & 0.4095 & 0.2774 & 0.3846 & 0.5569 & 0.2441 & 0.1718 & 0.3222 & 0.3498 & 0.1216 & 0.2714 \\
 & DISTS$\downarrow$ & 0.1208 & 0.0861 & 0.0563 & 0.1603 & 0.1525 & 0.1112 & 0.1952 & 0.1157 & 0.0814 & 0.0524 & 0.2297 & 0.2300 & 0.1895 & 0.2352 & 0.3079 & 0.1406 & 0.0818 & 0.1831 & 0.2055 & 0.0714 & 0.1515 \\
\midrule
Ours & PSNR$\uparrow$ & 20.53 & \ranksecond{34.23} & \ranksecond{28.20} & \rankbest{22.14} & \ranksecond{30.91} & \ranksecond{28.91} & 14.33 & 21.83 & 21.12 & \ranksecond{35.65} & \rankbest{20.36} & \rankbest{21.09} & \ranksecond{31.00} & \rankbest{21.22} & 11.13 & \rankbest{24.43} & 20.50 & \rankbest{20.45} & \rankbest{20.20} & \rankbest{29.97} & \ranksecond{24.07} \\
 & LPIPS$\downarrow$ & 0.2214 & 0.0819 & \ranksecond{0.1045} & \rankbest{0.1620} & \ranksecond{0.1176} & \ranksecond{0.1332} & \ranksecond{0.2716} & \ranksecond{0.2031} & 0.2021 & \ranksecond{0.0380} & \rankbest{0.2116} & \rankbest{0.2076} & \rankbest{0.2089} & \rankbest{0.2146} & 0.4657 & \rankbest{0.1190} & \ranksecond{0.1644} & \rankbest{0.1884} & \rankbest{0.2157} & \rankbest{0.0521} & \rankbest{0.1756} \\
 & DISTS$\downarrow$ & 0.0940 & \ranksecond{0.0582} & \rankbest{0.0522} & \rankbest{0.0628} & \ranksecond{0.0442} & \ranksecond{0.0510} & 0.1505 & \ranksecond{0.0874} & \ranksecond{0.0762} & \rankbest{0.0158} & \rankbest{0.1074} & \rankbest{0.0768} & \rankbest{0.1700} & \rankbest{0.0969} & 0.2465 & \rankbest{0.0590} & \rankbest{0.0652} & \rankbest{0.0816} & \rankbest{0.0830} & \rankbest{0.0259} & \rankbest{0.0803} \\
\bottomrule
\end{tabular*}}
\end{table*}

\begin{table*}[!tp]
\centering
\caption{\textbf{Category-wise restoration results on GGT-100K.} 500 pairs, 6 categories. \rankbest{Red bold} and \ranksecond{blue underline} mark the best and second-best values across all methods shown; ties share rank. All shown checkpoints cover the full dataset.}
\label{tab:three-set-ggt100k}
\fontsize{10}{11}\selectfont
\setlength{\tabcolsep}{1pt}
\renewcommand{\arraystretch}{1.02}
\resizebox{\textwidth}{!}{%
\begin{tabular*}{1.3\textwidth}{@{\extracolsep{\fill}}lc*{8}{c}}
\toprule
Method & Metric & GeneralMix & Haze & Low-light & OldPhoto & Rain & Snow & Overall \\
 & $n$ & 250 & 50 & 50 & 50 & 50 & 50 & 500 \\
\midrule
FoundIR~\cite{li2025foundir} & PSNR$\uparrow$ & \ranksecond{27.44} & 17.65 & 17.41 & \ranksecond{26.27} & \ranksecond{23.47} & \ranksecond{21.39} & \ranksecond{24.34} \\
 & LPIPS$\downarrow$ & 0.3310 & 0.3828 & 0.4207 & 0.3063 & 0.3736 & 0.3619 & 0.3500 \\
 & DISTS$\downarrow$ & 0.1984 & 0.2823 & 0.3375 & 0.1696 & 0.2156 & 0.2091 & 0.2206 \\
\midrule
FoundIR-v2~\cite{chen2026foundirv2} & PSNR$\uparrow$ & 25.33 & 17.63 & \ranksecond{18.52} & 24.86 & 21.67 & 20.50 & 22.98 \\
 & LPIPS$\downarrow$ & 0.2808 & 0.3083 & 0.3673 & 0.2621 & 0.3982 & 0.3436 & 0.3084 \\
 & DISTS$\downarrow$ & 0.1543 & 0.2233 & 0.2349 & 0.1449 & 0.2184 & 0.1928 & 0.1786 \\
\midrule
RealRestorer~\cite{yang2026realrestorer} & PSNR$\uparrow$ & 23.87 & 18.29 & 14.14 & 22.82 & 23.42 & 21.36 & 21.94 \\
 & LPIPS$\downarrow$ & 0.2992 & 0.3339 & 0.5998 & 0.2420 & \ranksecond{0.3388} & \ranksecond{0.2838} & 0.3295 \\
 & DISTS$\downarrow$ & 0.1797 & 0.2532 & 0.5107 & 0.1468 & 0.2140 & 0.1769 & 0.2200 \\
\midrule
FLUX.2-klein-9B~\cite{bfl2025flux2} & PSNR$\uparrow$ & 19.97 & 17.80 & 16.09 & 18.00 & 18.29 & 18.24 & 18.83 \\
 & LPIPS$\downarrow$ & 0.2683 & \ranksecond{0.2144} & \ranksecond{0.3261} & 0.3194 & 0.4300 & \ranksecond{0.2838} & 0.2915 \\
 & DISTS$\downarrow$ & 0.1536 & \rankbest{0.1232} & \rankbest{0.1748} & 0.1966 & 0.2415 & \ranksecond{0.1666} & \ranksecond{0.1671} \\
\midrule
Qwen Image 2.1~\cite{wu2025qwenimage} & PSNR$\uparrow$ & 24.26 & \ranksecond{18.62} & 18.30 & 23.14 & 21.85 & 21.28 & 22.45 \\
 & LPIPS$\downarrow$ & \ranksecond{0.2401} & 0.2551 & 0.3292 & \ranksecond{0.2069} & 0.3813 & 0.3146 & \ranksecond{0.2688} \\
 & DISTS$\downarrow$ & \ranksecond{0.1492} & 0.1912 & 0.2540 & \rankbest{0.1189} & \ranksecond{0.2095} & 0.1906 & 0.1710 \\
\midrule
Ours & PSNR$\uparrow$ & \rankbest{27.57} & \rankbest{21.76} & \rankbest{20.76} & \rankbest{27.26} & \rankbest{26.14} & \rankbest{24.85} & \rankbest{25.86} \\
 & LPIPS$\downarrow$ & \rankbest{0.2246} & \rankbest{0.1971} & \rankbest{0.3167} & \rankbest{0.1762} & \rankbest{0.2392} & \rankbest{0.2063} & \rankbest{0.2258} \\
 & DISTS$\downarrow$ & \rankbest{0.1438} & \ranksecond{0.1318} & \ranksecond{0.2252} & \ranksecond{0.1218} & \rankbest{0.1523} & \rankbest{0.1355} & \rankbest{0.1485} \\
\bottomrule
\end{tabular*}}
\end{table*}

\begin{table*}[!tp]
\centering
\caption{\textbf{Category-wise restoration results on CDD-11.}  \rankbest{Red bold}/\ranksecond{blue underline}: best/second within each group, with ties. $\dagger$: CDD-11 pretrained; ours uses it only for evaluation. H: haze; R: rain; S: snow.}
\label{tab:three-set-cdd11}
\scriptsize
\setlength{\tabcolsep}{1.5pt}
\renewcommand{\arraystretch}{1.08}
\begin{tabular*}{\textwidth}{@{\extracolsep{\fill}}l*{15}{c}@{}}
\toprule
Method & \multicolumn{3}{c}{H} & \multicolumn{3}{c}{R} & \multicolumn{3}{c}{S} & \multicolumn{3}{c}{H+R} & \multicolumn{3}{c}{H+S} \\
\cmidrule(lr){2-4}\cmidrule(lr){5-7}\cmidrule(lr){8-10}\cmidrule(lr){11-13}\cmidrule(lr){14-16}
 & PSNR$\uparrow$ & LPIPS$\downarrow$ & DISTS$\downarrow$ & PSNR$\uparrow$ & LPIPS$\downarrow$ & DISTS$\downarrow$ & PSNR$\uparrow$ & LPIPS$\downarrow$ & DISTS$\downarrow$ & PSNR$\uparrow$ & LPIPS$\downarrow$ & DISTS$\downarrow$ & PSNR$\uparrow$ & LPIPS$\downarrow$ & DISTS$\downarrow$ \\
\midrule
\multicolumn{16}{l}{\textit{Diffusion-based restoration}} \\
FoundIR~\cite{li2025foundir} & \ranksecond{19.96} & \rankbest{0.1333} & 0.1291 & \ranksecond{21.92} & 0.2681 & 0.1880 & \rankbest{23.50} & 0.2108 & 0.1367 & 18.22 & 0.3433 & 0.2294 & 17.45 & 0.2899 & 0.1841 \\
FoundIR-v2~\cite{chen2026foundirv2} & 17.69 & 0.1604 & \ranksecond{0.1121} & 20.54 & \ranksecond{0.1505} & \ranksecond{0.1027} & 20.75 & \ranksecond{0.1587} & 0.1074 & 15.91 & 0.2308 & 0.1651 & 16.96 & 0.2305 & 0.1592 \\
RealRestorer~\cite{yang2026realrestorer} & 15.90 & 0.2693 & 0.1813 & 20.56 & 0.1973 & 0.1275 & 19.89 & 0.2143 & 0.1356 & 17.42 & 0.2472 & 0.1693 & 16.50 & 0.2701 & 0.1828 \\
FLUX.2-klein-9B~\cite{bfl2025flux2} & 16.97 & 0.2076 & 0.1283 & 19.41 & 0.1745 & 0.1061 & 20.31 & \rankbest{0.1436} & \rankbest{0.0883} & \ranksecond{18.40} & \ranksecond{0.1906} & \ranksecond{0.1144} & \ranksecond{17.96} & \ranksecond{0.1929} & \rankbest{0.1143} \\
Qwen Image 2.1~\cite{wu2025qwenimage} & 17.78 & 0.1931 & 0.1278 & 20.38 & 0.1796 & 0.1102 & 20.78 & 0.1697 & \ranksecond{0.1016} & 18.38 & 0.2114 & 0.1433 & 17.92 & 0.2066 & 0.1351 \\
Ours & \rankbest{20.95} & \ranksecond{0.1572} & \rankbest{0.1007} & \rankbest{22.23} & \rankbest{0.1279} & \rankbest{0.0749} & \ranksecond{23.19} & 0.1642 & 0.1031 & \rankbest{21.72} & \rankbest{0.1345} & \rankbest{0.0820} & \rankbest{19.89} & \rankbest{0.1905} & \ranksecond{0.1211} \\
\midrule
\multicolumn{16}{l}{\textit{CDD-11-trained direct restoration (in-distribution reference)}} \\
MoCE-IR-S$^\dagger$~\cite{zamfir2025complexity} & \rankbest{32.07} & \rankbest{0.0106} & \rankbest{0.0104} & \ranksecond{34.15} & \rankbest{0.0334} & \ranksecond{0.0360} & \ranksecond{35.61} & \ranksecond{0.0223} & \ranksecond{0.0208} & \ranksecond{29.53} & \rankbest{0.0371} & \ranksecond{0.0380} & \rankbest{29.70} & \ranksecond{0.0353} & \ranksecond{0.0306} \\
MIRAGE-S$^\dagger$~\cite{ren2026efficient} & \ranksecond{31.85} & \ranksecond{0.0116} & \ranksecond{0.0111} & \rankbest{34.52} & \ranksecond{0.0335} & \rankbest{0.0336} & \rankbest{35.87} & \rankbest{0.0210} & \rankbest{0.0192} & \rankbest{29.77} & \ranksecond{0.0400} & \rankbest{0.0366} & \ranksecond{29.47} & \rankbest{0.0328} & \rankbest{0.0285} \\
\bottomrule
\end{tabular*}
\end{table*}

\begin{figure*}[!t]
\centering
\includegraphics[width=\textwidth]{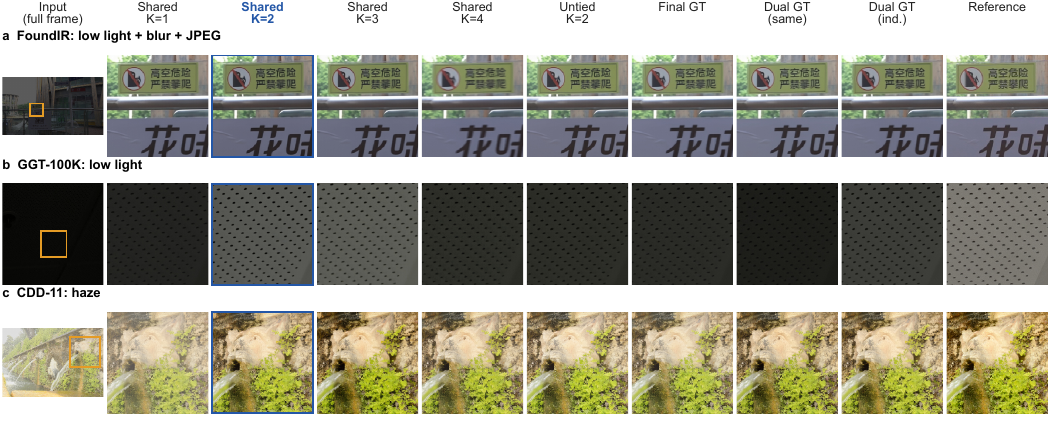}
\caption{\textbf{Visual comparison of the 4k ablations in Table~\ref{tab:core-ablation}.} Full-frame inputs mark the regions enlarged at identical coordinates for all eight variants and the reference. They illustrate local behavior; aggregate results are given in Table~\ref{tab:core-ablation}.}
\label{fig:core-ablation-visuals}
\end{figure*}

\begin{figure}[!tb]
\centering
\includegraphics[width=\columnwidth]{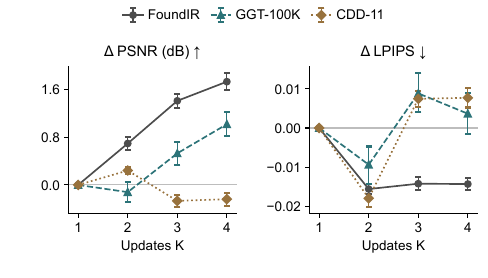}
\caption{\textbf{Exploratory conditioning-depth comparison.} Changes from $K=1$ at 2k updates on all 1,500/500/2,200 test pairs. Training schedules and supervised-exit counts differ. CDD-11 is absent from our restoration training. Whiskers: paired 95\% source-group bootstrap intervals (2,000 draws), excluding training-seed uncertainty.}
\label{fig:loop-quality-cost-overview}
\end{figure}

\begin{table}[!tb]
\centering\scriptsize
\setlength{\tabcolsep}{2pt}
\caption{\textbf{Depth, sharing, and supervision at 4k updates.} Entries: PSNR$\uparrow$/LPIPS$\downarrow$; M: trainable millions. All runs share a 10k learning-rate horizon and batch size 128. Blocks specify the comparison; the repeated shared $K=2$ row is the same checkpoint. CDD-11 uses all 2,200 pairs.}
\label{tab:core-ablation}
\resizebox{\columnwidth}{!}{%
\begin{tabular}{@{}lcccc@{}}
\toprule
Variant & M & FoundIR & GGT-100K & CDD-11 \\
\midrule
\multicolumn{5}{@{}l}{\textit{(a) Depth: shared weights, all-exit supervision}} \\
Shared $K=1$ & 11.60 & 22.05/0.1970 & 24.67/0.2518 & 16.56/0.2735 \\
Shared $K=2$ & 11.60 & 23.24/0.1723 & 25.06/0.2330 & 17.19/0.2586 \\
Shared $K=3$ & 11.60 & 23.53/0.1855 & 25.57/0.2410 & 16.63/0.2948 \\
Shared $K=4$ & 11.60 & 23.95/0.1902 & 25.98/0.2384 & 17.09/0.2873 \\
\midrule
\multicolumn{5}{@{}l}{\textit{(b) Sharing: $K=2$, anchored supervision}} \\
Shared $K=2$ & 11.60 & 23.24/0.1723 & 25.06/0.2330 & 17.19/0.2586 \\
Untied $K=2$ & 15.81 & 23.08/0.1847 & 25.07/0.2376 & 16.37/0.2776 \\
\midrule
\multicolumn{5}{@{}l}{\textit{(c) Supervision: $K=2$, shared weights}} \\
Anchored & 11.60 & 23.24/0.1723 & 25.06/0.2330 & 17.19/0.2586 \\
Final GT & 11.60 & 22.46/0.1878 & 25.01/0.2414 & 17.02/0.2644 \\
Dual GT (same) & 11.60 & 22.33/0.1891 & 24.79/0.2393 & 16.85/0.2615 \\
Dual GT (ind.) & 11.60 & 23.13/0.1845 & 25.30/0.2258 & 16.92/0.2669 \\
\bottomrule
\end{tabular}}
\end{table}

\begin{table}[!tb]
\centering\scriptsize
\setlength{\tabcolsep}{3pt}
\caption{\textbf{Measured inference latency across loop depths.}
Recorded median inference latency varies by less than 0.4\%
across $K=1$--$4$ on each dataset in single-run measurements.
All depths retain eight denoising steps per image or tile. The training column reports supervised DiT calls per example.}
\label{tab:depth-cost}
\begin{tabular}{@{}lcccc@{}}
\toprule
$K$ & Train calls & FoundIR & GGT-100K & CDD-11 \\
\midrule
1 & 1 & 70.336 & 11.724 & 8.604 \\
2 & 2 & 70.566 & 11.760 & 8.630 \\
3 & 3 & 70.346 & 11.727 & 8.607 \\
4 & 4 & 70.379 & 11.732 & 8.614 \\
\bottomrule
\end{tabular}
\end{table}

\begin{figure}[!t]
\centering
\includegraphics[width=\columnwidth]{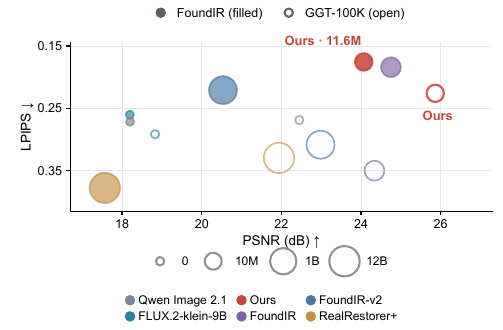}
\caption{\textbf{Restoration quality and adaptation size.} Color identifies the model; filled/open circles denote FoundIR/GGT-100K. Circle area increases with $\log_{10}(1+P)$, where $P$ is the trainable parameter count in millions; a minimum marker represents zero. Frozen weights are excluded. Appendix~\ref{sec:parameter-efficiency} gives the parameter--quality frontiers on all three datasets.}
\label{fig:parameter-quality}
\end{figure}

\subsection{Protocol}
The main model uses the official Qwen Image 2.1 Turbo backbone, 64 slots of width 512, and two shared condition updates. We train for 50k updates with batch size 128, equally sampling FoundIR and GGT-100K, a learning rate of $10^{-4}$, and paired random $512\times512$ crops. Generic and category prompts are mixed equally during training; evaluation uses generic prompts without task labels. CDD-11 is used only for evaluation. Full settings appear in Appendix~\ref{sec:implementation-details}.

Evaluation uses 1,500 image pairs from
FoundIR~\cite{li2025foundir},
500 from GGT-100K~\cite{kong2026ggt100k},
and 1,000 from the five non-low-light categories of
CDD-11~\cite{guo2024onerestore}.
These evaluation sets cover 20, 6, and 5 degradation
categories, respectively.
The main comparisons report PSNR, LPIPS~\cite{zhang2018lpips}, and DISTS~\cite{ding2020dists}. The core ablations report PSNR and LPIPS to compare pixel fidelity and perceptual similarity. Scores average per-image measurements, with PSNR averaged in dB. Appendix~\ref{sec:implementation-details} provides metric implementation details.

\subsection{Comparison with existing methods}
Tables~\ref{tab:three-set-foundir}--\ref{tab:three-set-cdd11} compare diffusion-based and direct restoration methods. \rankbest{Red bold}/\ranksecond{blue underline} mark best/second-best values within each method group. CDD-11-pretrained checkpoints form a separate reference group. Appendix~\ref{sec:three-set-tables} gives training exposure and inference settings.

\paragraph{Restoration fidelity.}
Ours achieves the lowest Overall LPIPS and DISTS on FoundIR and GGT-100K among methods evaluated on the full datasets. Relative to FLUX.2-klein-9B, LPIPS decreases by 32.5\% and 22.5\%, respectively, while PSNR increases by 5.88 and 7.03 dB. On GGT-100K, PSNR and LPIPS rank first in all six categories. FoundIR DISTS ranks first in 12 of 20 categories and among the top two in 17. These results demonstrate strong pixel and reference-based perceptual fidelity across diverse restoration tasks.

\paragraph{Cross-dataset evaluation.}
Table~\ref{tab:three-set-cdd11} compares results on the five CDD-11 degradation categories without low-light. Our model uses CDD-11 only for evaluation. Across these five categories (1,000 images), ours achieves 21.60 dB PSNR, 0.1549 LPIPS, and 0.0964 DISTS, compared with 18.61 dB, 0.1819, and 0.1103 for FLUX.2-klein-9B. CDD-11-trained MoCE-IR-S~\cite{zamfir2025complexity} and MIRAGE-S~\cite{ren2026efficient} provide in-distribution references in a separate block.

\paragraph{Parameter efficiency.}
The PSNR--LPIPS comparison (Fig.~\ref{fig:parameter-quality}) shows strong restoration fidelity with only 11.60M trainable parameters. Ours lies on both parameter--quality frontiers on FoundIR and GGT-100K (Appendix~\ref{sec:parameter-efficiency}). Its adapter is 74.2\% smaller than one 45M DiffRes FDI adapter~\cite{wang2025diffres} and 97.1\% smaller than the 400M FluxIR adapter~\cite{deng2025fluxir}. The appendix also includes the 8.5M OSEDiff LoRA reference~\cite{wu2024osediff} and CDD-11 results.

\paragraph{Visual comparisons.}
\label{sec:qualitative-comparison}
Figure~\ref{fig:qualitative-api-main} illustrates recovered flower detail under low light and blur, snow removal around fine branches, and rain removal around a park bench. Full frames accompany identical-coordinate crops for direct inspection of scene structure and local detail. Appendix~\ref{sec:qualitative-api} provides further visual comparisons.

\subsection{Ablations and component analyses}
\label{sec:loop-quality-cost}
\paragraph{Depth and its cost.}
Table~\ref{tab:core-ablation} compares eight 4k configurations with matched data and learning-rate horizons but unequal computation. Each depth is trained separately and evaluated at its training depth; this does not test inference-depth extrapolation. Among shared-depth variants, $K=2$ gives the lowest LPIPS on all datasets and the highest CDD-11 PSNR. Shared $K=4$ gives the highest FoundIR/GGT-100K PSNR, exceeding $K=1$ by 1.90/1.31\,dB. Recorded median latency varies by less than 0.4\% (Table~\ref{tab:depth-cost}), but single-run timings do not establish runtime equivalence. Deeper loops add conditioning computation and supervised training exits while retaining eight denoising steps.

\paragraph{Weight sharing.}
At $K=2$ with anchored supervision, sharing saves 26.6\% of trainable parameters (11.60M versus 15.81M) and lowers LPIPS on all three datasets. PSNR improves on FoundIR/CDD-11 and is 0.01\,dB lower on GGT-100K.

\paragraph{Supervision.}
At shared $K=2$, Anchored improves both metrics over Final GT and Dual GT (same) on all three datasets. Against Dual GT (ind.), it improves both metrics on FoundIR/CDD-11 but worsens them on GGT-100K. This comparison matches per-exit noise/time sampling and loss weights while changing the second bridge and target; the anchoring benefit is dataset-dependent. Appendix~\ref{sec:matched-ablation} details the supervision controls, including time-sampling differences between the two Dual GT variants. The separate 2k exploration uses different schedules (Fig.~\ref{fig:loop-quality-cost-overview}; Appendix~\ref{sec:loop-quality-cost-2k}) and does not select $K$ for the 4k study.

Figure~\ref{fig:core-ablation-visuals} shows identical-coordinate enlargements for all eight variants on three examples selected for favorable shared $K=2$ appearance; Table~\ref{tab:core-ablation} reports aggregate performance.

\paragraph{Other component studies.}
Appendix~\ref{sec:other-components} reports slot capacity at 2k and prompt training at 10k. Their distinct protocols are kept separate from the core 4k controls.

\section{Limitations}
Generalization to complex degradation mixtures remains challenging, particularly when low light obscures scene details, as observed on CDD-11. The conditioning interface operates through a frozen generator, so restoration remains dependent on its pretrained representations and generative prior. A compact trainable adapter also retains the computation and memory requirements of the full backbone at inference. The current formulation uses a fixed trained loop depth; adaptive depth and extension to other generators remain directions for future work.

\section{Conclusion}
Looped Conditioning adapts frozen multimodal generators through an 11.60M-parameter recurrent interface, separating condition processing from the native denoising schedule. Shared slot updates integrate image--prompt observations, while a Connector supplies residuals at native conditioning positions without altering pretrained weights or the image-token path. The model achieves the lowest overall LPIPS and DISTS on FoundIR and GGT-100K among evaluated methods with complete-dataset coverage. Component studies show dataset-dependent effects of depth and supervision, supporting recurrent conditioning as a practical restoration interface while leaving depth extrapolation and broader cross-dataset generalization for future study.

\section{LLM Usage Statement}
We used GPT to assist with language editing and visualization code. Quantitative analyses were based on recorded experimental outputs, and LLM-assisted claims were checked against the available data and implementation. LLM assistance did not replace experimental evaluation. The authors retain full responsibility for the accuracy, originality, and integrity of the manuscript and its conclusions.
{\small
\bibliographystyle{ieeenat_fullname}
\bibliography{main}
}
\clearpage
\appendix
\raggedbottom
\makeatletter
\setlength{\@fptop}{0pt}
\setlength{\@fpsep}{12pt}
\setlength{\@fpbot}{0pt plus 1fil}
\setlength{\@dblfptop}{0pt}
\setlength{\@dblfpsep}{12pt}
\setlength{\@dblfpbot}{0pt plus 1fil}
\makeatother
\renewcommand{\topfraction}{0.95}
\renewcommand{\textfraction}{0.05}
\renewcommand{\dbltopfraction}{0.95}
\maketitlesupplementary
\section{Experimental setup}
\label{sec:implementation-details}
Inference uses the degraded image and prompt only. The slot module is unrolled to the selected exit, the Connector produces a condition residual, and the native sampler generates the output. One rendering trajectory includes all eight denoising steps of the Turbo backbone. For tiled restoration, the same procedure is applied independently to each tile before assembly. The schematic's target-image encoder supplies clean latent targets during training.

In Fig.~\ref{fig:loop-connector}, $S_k^{\mathrm{SA}}$ and $S_k^{\mathrm{CA}}$ denote the intermediate states $U_k$ and $V_k$, respectively. Self-attention mixes information among slots, cross-attention reads the fixed observations, and the FFN transforms each updated slot. The diagram also indicates continued recurrence with $S_{k+1}$; throughout the equations, $S_k$ denotes the state after exactly $k$ complete updates. A Connector exit reads $S_k$ after the FFN residual. Each iteration reuses the same observations and parameters, so the added depth changes condition processing without another VL encoding or image-generation pass.

Slots form an internal conditioning state with a shared learned initialization for each input. The Connector reads this state into existing native positions.

The ``Native Proj.'' in Fig.~\ref{fig:loop-connector} is the pretrained $\operatorname{txt\_in}$ projection, whose output $T$ contains features for all native conditioning positions. The Connector's Linear layer maps normalized $T$ to width 512 before the attention module's query projection. Keys and values are formed from normalized slots. Attention returns one residual feature per existing native position by reading the 64-slot state. The mask permits residuals at valid non-image positions, leaving image-token features unchanged at the injection point.

The output projection weight and bias are initialized to zero, giving $T_k=T$ at initialization. Training subsequently learns the residual features without an explicit norm constraint. The adapter contains 11,602,435 trainable parameters. The observation projection, slots, and step embeddings contain 2,105,856, 32,768, and 1,024 parameters, respectively. The shared recurrent block contains 4,204,035 parameters, and the Connector contains 5,258,752.

The anchor target corrects the endpoint of the second training state. In particular,
\begin{equation}
 u_2=\epsilon_2-\hat z_1+\frac{\hat z_1-z^*}{\sigma_2}.
\end{equation}
The final term retains the paired clean reference when the first estimate is imperfect. The lower bound $\sigma_2\geq0.1$ limits the scale of this endpoint-correction term. Detaching $\hat z_1$ blocks gradients through the re-noising transition. The second condition state remains differentiably connected to the first slot update, so both exits train the shared slot module and Connector. This transition constructs training latents; inference follows the native sampling schedule under the final condition.

For $m$ slots, $N$ observation positions, and hidden width $d$, attention mixing per shared update costs $\mathcal{O}(m^2d+Nmd)$. Projections and FFNs contribute additional computation, and each Connector readout has an attention-mixing cost of $\mathcal{O}(Nmd)$. Increasing loop depth adds adapter computation while retaining the same number of native DiT sampling evaluations. Section~\ref{sec:matched-ablation} reports end-to-end latency and peak allocated memory across $K=1$--$4$.

\subsection{Training and metric implementation}
Our main configuration adapts the official Qwen Image 2.1 Turbo backbone with 64 slots, hidden width 512, and two shared condition updates. The vision--language encoder, diffusion transformer, and autoencoder remain frozen. The main run uses 50,000 optimizer updates, a global batch of 128 comprising 64 FoundIR and 64 GGT-100K pairs, and four gradient-accumulation microsteps. The learning rate is $10^{-4}$ with 100 warm-up updates, zero weight decay, and gradient clipping at 1. Paired random $512\times512$ crops and horizontal flips are used during training, with seed 20261022. Each training example uses a generic or category-specific restoration prompt with probability 0.5. The main comparison uses generic inference without supplied degradation labels. Our model uses CDD-11 only for evaluation.

Evaluation comprises 1,500 FoundIR pairs across 20 categories, 500 GGT-100K pairs across six categories, and 2,200 CDD-11 pairs across 11 categories. Sample identities and original output geometry are fixed across methods. CDD-11 contains 200 source scenes with 11 degraded variants each. The common geometry policy permits padding and tiling, removes padding after restoration, and prohibits resizing a generated image to match its reference. The Qwen Image 2.1 baseline uses the official Turbo checkpoint without our learned conditioning module. Both this baseline and our model use eight denoising steps, inference seed 42, guidance scale 1, and disabled KV caching. Appendix~\ref{sec:three-set-tables} records the geometry policy and external-model settings.

\paragraph{Metrics and uncertainty.}
Full-reference evaluation uses PSNR, SSIM~\cite{wang2004ssim}, LPIPS~\cite{zhang2018lpips}, and DISTS~\cite{ding2020dists}. No-reference evaluation uses NIQE~\cite{mittal2013niqe}, LIQE~\cite{zhang2023liqe}, MUSIQ~\cite{ke2021musiq}, CLIP-IQA~\cite{wang2023clipiqa}, and MANIQA~\cite{yang2022maniqa}. The main tables present PSNR, LPIPS, and DISTS, and the accompanying numerical data retain all nine metrics across all three datasets. Dataset scores are means of per-image measurements; PSNR is averaged in dB. All methods use the same metric versions, and each metric is reported separately. Intervals in Fig.~\ref{fig:loop-quality-cost-overview} use paired source-group bootstrap resampling, preserving dependence between degraded variants of one source image. They quantify test-source uncertainty for the evaluated checkpoints, excluding variation across training seeds.

\paragraph{Study scope.}
The final 50k model provides the main system comparison. Eight core ablations use 4k checkpoints from common 10k learning-rate schedules, with different training computation across depth and supervision controls. Separate 2k depth/slot studies and matched 10k non-Turbo prompt runs retain their own settings. These studies use one training seed; their update budgets are identified in each display.

\subsection{Evaluation protocol and comparators}
\label{sec:three-set-tables}
Evaluation covers complete datasets: 1,500 FoundIR pairs, 500 GGT-100K pairs, and 2,200 CDD-11 pairs. Table~\ref{tab:three-set-cdd11} displays only the five CDD-11 categories without low-light (1,000 pairs). The same images, output geometry, and metric implementations are used for every method. Tables rank the displayed values, with ties sharing rank: \rankbest{red bold} denotes the best and \ranksecond{blue underline} the second best. CDD-11-trained models form a separate reference group.

\paragraph{Image geometry and metrics.}
The common geometry policy uses a maximum full-image area of 1,048,576 pixels, maximum side length 2,048, tile size 1,024, overlap 256, and alignment multiple 32. Larger inputs are tiled and assembled at their original dimensions; generated images are not resized to match the reference. PSNR uses RGB values in $[0,1]$, SSIM uses a Gaussian window, and LPIPS uses AlexNet with inputs in $[-1,1]$. MANIQA uses the KonIQ configuration. Implementations are PyIQA 0.1.16, LPIPS 0.1.4, and TorchMetrics 1.8.2. Scores are per-image means. The CDD-11 groups with and without low-light partition all 2,200 images.

\paragraph{Public pretrained comparators.}
FoundIR~\cite{li2025foundir} uses its generalist EMA weights and four sampling steps. FoundIR-v2~\cite{chen2026foundirv2} uses RealVisXL, the accompanying VAE, and LLaVA content captions derived from degraded inputs, with 20 steps and guidance 5. RealRestorer+~\cite{yang2026realrestorer} uses 28 steps, guidance 3, and BF16, with native $1\times$ output geometry. Qwen Image 2.1~\cite{wu2025qwenimage} uses the Turbo configuration with eight sampling steps. FLUX.2-klein-9B~\cite{bfl2025flux2} uses four steps, guidance 1, BF16, and the same generic restoration prompt as ours. All public checkpoints are evaluated without additional fine-tuning.

\paragraph{CDD-11-trained references.}
MoCE-IR-S~\cite{zamfir2025complexity} and MIRAGE-S~\cite{ren2026efficient} contain 11.48M and 9.68M parameters, respectively. Their CDD-11-trained checkpoints cover all 2,200 CDD-11 images and are reported as in-distribution references. MoCE-IR retains its stochastic expert routing with a fixed sample/tile seed. Both models follow the common output-geometry and metric protocol.

\paragraph{Component-study settings.}
The eight core configurations use 4k checkpoints, common 10k learning-rate horizons, eight GPUs, and 16 accumulation steps. The earlier depth figure and slot table use 2k checkpoints: their $K=2,M=64$ model comes from the 50k main run, whereas the other configurations use 10k horizons. The prompt study uses three matched 10k non-Turbo runs with 40-step inference. Each display identifies its update budget.

\section{Additional component analyses}
\subsection{Depth, sharing, and supervision at a common update count}
\label{sec:matched-ablation}
Table~\ref{tab:core-ablation} compares eight configurations evaluated at 4,000 updates using PSNR and LPIPS. All use the same 10k learning-rate horizon, learning rate $10^{-4}$, 100 warm-up updates, batch size 128, and eight GPUs with 16 accumulation steps. Training pairs, balanced source sampling, seed, crop augmentation, and prompt mixture match across runs. All use 64 slots of width 512, generic inference, and eight Turbo sampling steps. Evaluation uses all 1,500/500/2,200 pairs from FoundIR/GGT-100K/CDD-11. The depth comparison supervises all $K$ exits with normalized equal weights, requiring $K$ frozen-DiT evaluations per training example. Inference uses only the final condition for one native trajectory.

\paragraph{Weight sharing.}
Shared $K=1,2,3,4$ models have 11,601,923, 11,602,435, 11,602,947, and 11,603,459 trainable parameters: each additional step embedding adds only 512 parameters. The untied $K=2$ model duplicates the recurrent block and contains 15,806,470 parameters. Sharing therefore saves 26.6\% relative to the untied adapter.

\paragraph{Direct GT supervision controls.}
The three alternatives retain the shared $K=2$ interface and change its training latents and exit losses. \emph{Final GT} supervises only the final condition on the ordinary GT--noise bridge. \emph{Dual GT (same)} supervises both conditions on the same noisy GT latent, noise sample, and time, averaging their losses. \emph{Dual GT (ind.)} uses independent GT--noise bridges at the two exits, with the same per-exit noise/time draws and second-exit lower bound $\sigma_2\geq0.1$ as anchored training. It replaces the first-exit estimate in the second bridge with the clean GT latent; both loss weights remain $1/2$. Final GT versus dual GT (same) tests adding an auxiliary first-exit loss at fixed inference depth, although loss normalization changes its final-exit weight from 1 to 1/2. Dual GT (same) versus dual GT (ind.) changes both bridge sampling and the second-exit time distribution, so it does not isolate independence alone. Anchored versus dual GT (ind.) holds per-exit draws, time ranges, and loss weights fixed while changing the second bridge from a detached estimate to clean GT and the corresponding velocity target. These are objective-level interventions within the same recurrent interface.

\begin{table}[!tb]
\centering\scriptsize
\setlength{\tabcolsep}{3pt}
\caption{\textbf{Inference timing and allocated memory at 4k.} One evaluation run per configuration on a PPU. Seconds per image include condition computation, sampling and tile assembly, excluding loading, PNG writing and metrics. Warm-up images are retained.}
\label{tab:loop-cost-summary}
\begin{tabular}{@{}lcccc@{}}
\toprule
Dataset & $K$ & Median (s) & P90 (s) & GiB \\
\midrule
FoundIR & 1 & 70.336 & 140.681 & 36.906 \\
 & 2 & 70.566 & 141.077 & 36.905 \\
 & 3 & 70.346 & 140.701 & 36.906 \\
 & 4 & 70.379 & 140.825 & 36.906 \\
GGT-100K & 1 & 11.724 & 11.732 & 36.906 \\
 & 2 & 11.760 & 11.774 & 36.905 \\
 & 3 & 11.727 & 11.734 & 36.905 \\
 & 4 & 11.732 & 11.744 & 36.906 \\
CDD-11 & 1 & 8.604 & 8.614 & 35.351 \\
 & 2 & 8.630 & 8.642 & 35.351 \\
 & 3 & 8.607 & 8.615 & 35.351 \\
 & 4 & 8.614 & 8.627 & 35.351 \\
\bottomrule
\end{tabular}
\end{table}

\paragraph{Training and inference cost.}
Equal update counts do not imply equal computation. At 4,000 updates and batch size 128, each run consumes 512,000 training examples. Supervising all $K$ exits requires 512,000, 1,024,000, 1,536,000, or 2,048,000 DiT evaluations for $K=1,2,3,4$, respectively, with gradients propagated to the conditions. Final GT at shared $K=2$ uses one supervised DiT call per example; the other $K=2$ controls use two. Frozen weights do not eliminate the backward computation needed to train their inputs. These call counts are not FLOPs or elapsed-time estimates, and they omit validation and checkpointing. Comparable training wall times are unavailable in the audited local artifacts.

Table~\ref{tab:loop-cost-summary} reports median and 90th-percentile inference latency and peak allocated memory, recomputed from the recorded per-image timings. Each configuration has one run on a PPU, including warm-up images. CUDA synchronization brackets restoration, including condition computation, sampling, and tile assembly; model loading, image-file reading/writing, and metric evaluation are excluded. FoundIR is tiled; GGT-100K and CDD-11 use full images. Across shared depths, dataset-level median latency ranges differ by less than 0.4\%, with no monotonic ordering. These unpaired run-level measurements do not isolate the added adapter computation or demonstrate equivalent runtime. No equal-compute training comparison or repeated hardware-timing study is available.

\subsection{Historical 2k depth comparison with different schedules}
\label{sec:loop-quality-cost-2k}
Figure~\ref{fig:loop-quality-cost-overview} shows the earlier exploratory depth results. The four models are evaluated at 2,000 updates with the same eight-step sampler. The $K=2$ run uses a 50k learning-rate horizon, while $K=1,3,4$ use 10k horizons. Each run supervises all $K$ exits with normalized equal loss weights. Global batch size is 128: 32 GPUs and four accumulation steps for $K=2$, and eight GPUs and sixteen steps otherwise. These differing schedules preclude a controlled attribution of the observed differences to depth alone.

\paragraph{Paired quality estimates.}
The depth figure reports mean changes $m_K-m_1$ with pointwise 95\% percentile intervals from 2,000 paired source-group bootstrap draws. All configurations are resampled together, using 1,500 source groups for FoundIR, 250 for GGT-100K, and 200 for CDD-11. This preserves dependence between degraded variants of one scene. Intervals describe test-source uncertainty for these checkpoints.

\subsection{Slot capacity and training prompts}
\label{sec:other-components}
\begin{table}[!tb]
\centering\small
\setlength{\tabcolsep}{3pt}
\caption{\textbf{Slot capacity.} $K=2$, 2k updates, Turbo8; exploratory checkpoints from different training schedules (Appendix~\ref{sec:three-set-tables}).}
\label{tab:ablation-slots}
\begin{tabular}{@{}lcccccc@{}}
\toprule
Slots & \multicolumn{2}{c}{FoundIR} & \multicolumn{2}{c}{GGT-100K} & \multicolumn{2}{c}{CDD-11} \\
 & PSNR$\uparrow$ & LPIPS$\downarrow$ & PSNR$\uparrow$ & LPIPS$\downarrow$ & PSNR$\uparrow$ & LPIPS$\downarrow$ \\
\midrule
16 & \ranksecond{22.01} & \rankbest{0.189} & \rankbest{24.57} & 0.254 & \rankbest{17.33} & \ranksecond{0.270} \\
32 & 21.77 & \ranksecond{0.191} & \ranksecond{24.45} & \ranksecond{0.242} & \ranksecond{17.12} & 0.272 \\
64 & \rankbest{22.09} & 0.192 & \ranksecond{24.45} & \rankbest{0.237} & 16.98 & \rankbest{0.259} \\
\bottomrule
\end{tabular}
\end{table}

\begin{table}[!tb]
\centering\small
\setlength{\tabcolsep}{3pt}
\caption{\textbf{Training prompts.} Matched 10k non-Turbo runs; all rows use generic inference without task labels.}
\label{tab:ablation-prompts}
\begin{tabular}{@{}lcccccc@{}}
\toprule
Training & \multicolumn{2}{c}{FoundIR} & \multicolumn{2}{c}{GGT-100K} & \multicolumn{2}{c}{CDD-11} \\
 & PSNR$\uparrow$ & LPIPS$\downarrow$ & PSNR$\uparrow$ & LPIPS$\downarrow$ & PSNR$\uparrow$ & LPIPS$\downarrow$ \\
\midrule
Generic & \ranksecond{22.26} & \ranksecond{0.190} & 24.40 & 0.229 & \ranksecond{17.12} & \ranksecond{0.257} \\
Category & 21.49 & 0.193 & \ranksecond{24.46} & \ranksecond{0.228} & 17.05 & 0.269 \\
Mixed & \rankbest{22.65} & \rankbest{0.173} & \rankbest{24.89} & \rankbest{0.213} & \rankbest{17.20} & \rankbest{0.254} \\
\bottomrule
\end{tabular}
\end{table}

\paragraph{Slot capacity.}
Table~\ref{tab:ablation-slots} compares 16, 32, and 64 slots at $K=2$ and 2k updates. The 64-slot checkpoint gives the highest FoundIR PSNR and lowest LPIPS on GGT-100K and CDD-11 among these configurations. Sixteen slots give the highest PSNR on GGT-100K and CDD-11. Appendix~\ref{sec:three-set-tables} records the training schedules for this early-checkpoint comparison.

\paragraph{Training prompt mixture.}
Table~\ref{tab:ablation-prompts} compares matched generic-only, category-only, and mixed-prompt training with fixed generic inference. Mixed training achieves the highest PSNR and lowest LPIPS on all three datasets. This study uses the non-Turbo backbone, 10k updates, and 40 sampling steps. Task-assisted inference and all nine metrics appear in Table~\ref{tab:three-set-prompts}.

\subsection{Prompt training and inference}
\label{sec:prompt-appendix}
Table~\ref{tab:three-set-prompts} extends the main prompt ablation to all nine metrics and category-assisted inference. Three independently trained non-Turbo models use generic-only, category-only, or equally mixed generic/category prompts for 10k updates. Every model uses 40 sampling steps. Generic inference receives no degradation labels; category-assisted inference uses the supplied category.

\begin{table*}[!tp]
\centering
\small
\setlength{\tabcolsep}{3pt}
\caption{\textbf{Separate 40-step prompt study at 10k updates.} Rows give training / inference prompt types. Mixed training uses generic and category prompts equally. Category inference uses supplied degradation labels. Ranks compare training strategies within each dataset and inference type.}
\label{tab:three-set-prompts}
\begin{tabular}{@{}lccccccccc@{}}
\toprule
 & \multicolumn{4}{c}{Full-reference} & \multicolumn{5}{c}{No-reference} \\
\cmidrule(lr){2-5}\cmidrule(lr){6-10}
Configuration & PSNR$\uparrow$ & SSIM$\uparrow$ & LPIPS$\downarrow$ & DISTS$\downarrow$ & NIQE$\downarrow$ & LIQE$\uparrow$ & MUSIQ$\uparrow$ & CLIP-IQA$\uparrow$ & MANIQA$\uparrow$ \\
\midrule
\multicolumn{10}{@{}l}{\textbf{FoundIR} (1500 pairs)} \\
Generic / Generic & \ranksecond{22.2639} & \ranksecond{0.7383} & \ranksecond{0.1895} & \ranksecond{0.0854} & 5.4340 & 2.6185 & 54.9338 & 0.3883 & 0.3078 \\
Generic / Category & 22.0968 & 0.7340 & 0.1951 & 0.0891 & 5.5153 & 2.5327 & 54.1713 & 0.3798 & 0.3028 \\
Category / Generic & 21.4891 & 0.7320 & 0.1930 & 0.0908 & \rankbest{5.3225} & \ranksecond{2.7653} & \rankbest{56.2118} & \rankbest{0.4029} & \ranksecond{0.3154} \\
Category / Category & \ranksecond{22.7162} & \ranksecond{0.7486} & \ranksecond{0.1769} & \ranksecond{0.0780} & \rankbest{5.3118} & \ranksecond{2.7399} & \rankbest{55.5064} & \rankbest{0.3964} & \ranksecond{0.3111} \\
Mixed / Generic & \rankbest{22.6507} & \rankbest{0.7557} & \rankbest{0.1730} & \rankbest{0.0713} & \ranksecond{5.3591} & \rankbest{2.8411} & \ranksecond{56.1398} & \ranksecond{0.3991} & \rankbest{0.3161} \\
Mixed / Category & \rankbest{22.8302} & \rankbest{0.7568} & \rankbest{0.1750} & \rankbest{0.0731} & \ranksecond{5.3960} & \rankbest{2.7615} & \ranksecond{55.5010} & \ranksecond{0.3926} & \rankbest{0.3119} \\
\midrule
\multicolumn{10}{@{}l}{\textbf{GGT-100K} (500 pairs)} \\
Generic / Generic & 24.4011 & 0.7162 & 0.2289 & \ranksecond{0.1457} & 7.2705 & \ranksecond{2.3654} & 54.4942 & 0.4576 & \ranksecond{0.2918} \\
Generic / Category & 24.5038 & 0.7206 & 0.2300 & 0.1475 & 7.3838 & 2.3266 & 53.8637 & 0.4493 & 0.2881 \\
Category / Generic & \ranksecond{24.4650} & \ranksecond{0.7214} & \ranksecond{0.2276} & 0.1462 & \ranksecond{7.2239} & 2.3432 & \ranksecond{54.9632} & \rankbest{0.4699} & 0.2906 \\
Category / Category & \rankbest{24.9735} & \ranksecond{0.7333} & \ranksecond{0.2132} & \ranksecond{0.1362} & \ranksecond{7.0616} & \ranksecond{2.4571} & \ranksecond{55.9547} & \ranksecond{0.4773} & \ranksecond{0.2965} \\
Mixed / Generic & \rankbest{24.8876} & \rankbest{0.7334} & \rankbest{0.2126} & \rankbest{0.1294} & \rankbest{7.0421} & \rankbest{2.5662} & \rankbest{56.2924} & \ranksecond{0.4692} & \rankbest{0.2990} \\
Mixed / Category & \ranksecond{24.9466} & \rankbest{0.7344} & \rankbest{0.2061} & \rankbest{0.1261} & \rankbest{6.8922} & \rankbest{2.6981} & \rankbest{58.0632} & \rankbest{0.4858} & \rankbest{0.3075} \\
\midrule
\multicolumn{10}{@{}l}{\textbf{CDD-11} (1000 pairs)} \\
Generic / Generic & \ranksecond{17.1236} & \rankbest{0.6183} & \ranksecond{0.2570} & \ranksecond{0.1415} & \ranksecond{4.8585} & \ranksecond{3.4970} & \ranksecond{66.1849} & 0.5804 & \ranksecond{0.3859} \\
Generic / Category & \ranksecond{17.0539} & \rankbest{0.6141} & \ranksecond{0.2632} & 0.1463 & 4.9385 & 3.4266 & 65.7180 & 0.5697 & 0.3823 \\
Category / Generic & 17.0508 & 0.5974 & 0.2689 & 0.1517 & 5.0366 & 3.3911 & 64.9131 & \ranksecond{0.5805} & \rankbest{0.3869} \\
Category / Category & 16.8136 & 0.5893 & 0.2634 & \ranksecond{0.1428} & \ranksecond{4.8065} & \ranksecond{3.5886} & \ranksecond{66.4995} & \ranksecond{0.5906} & \rankbest{0.3945} \\
Mixed / Generic & \rankbest{17.2021} & \ranksecond{0.6147} & \rankbest{0.2535} & \rankbest{0.1345} & \rankbest{4.7698} & \rankbest{3.6099} & \rankbest{66.2823} & \rankbest{0.5958} & 0.3857 \\
Mixed / Category & \rankbest{17.1941} & \ranksecond{0.6121} & \rankbest{0.2527} & \rankbest{0.1352} & \rankbest{4.7617} & \rankbest{3.6558} & \rankbest{66.8129} & \rankbest{0.5972} & \ranksecond{0.3898} \\
\bottomrule
\end{tabular}
\end{table*}

Mixed-prompt training gives the lowest LPIPS under generic inference on all three datasets: 0.1730 on FoundIR, 0.2126 on GGT-100K, and 0.2535 on CDD-11. Category-assisted inference further lowers LPIPS to 0.2061 on GGT-100K and 0.2527 on CDD-11, while FoundIR LPIPS is 0.1750. The main system comparisons consistently use generic inference.

Appendix~\ref{sec:restoration-prompts} gives the exact generic instruction, category suffix, and dataset-specific category descriptions.

\section{Parameter efficiency}
\label{sec:parameter-efficiency}
\begin{figure*}[!tp]
\centering
\includegraphics[width=\textwidth]{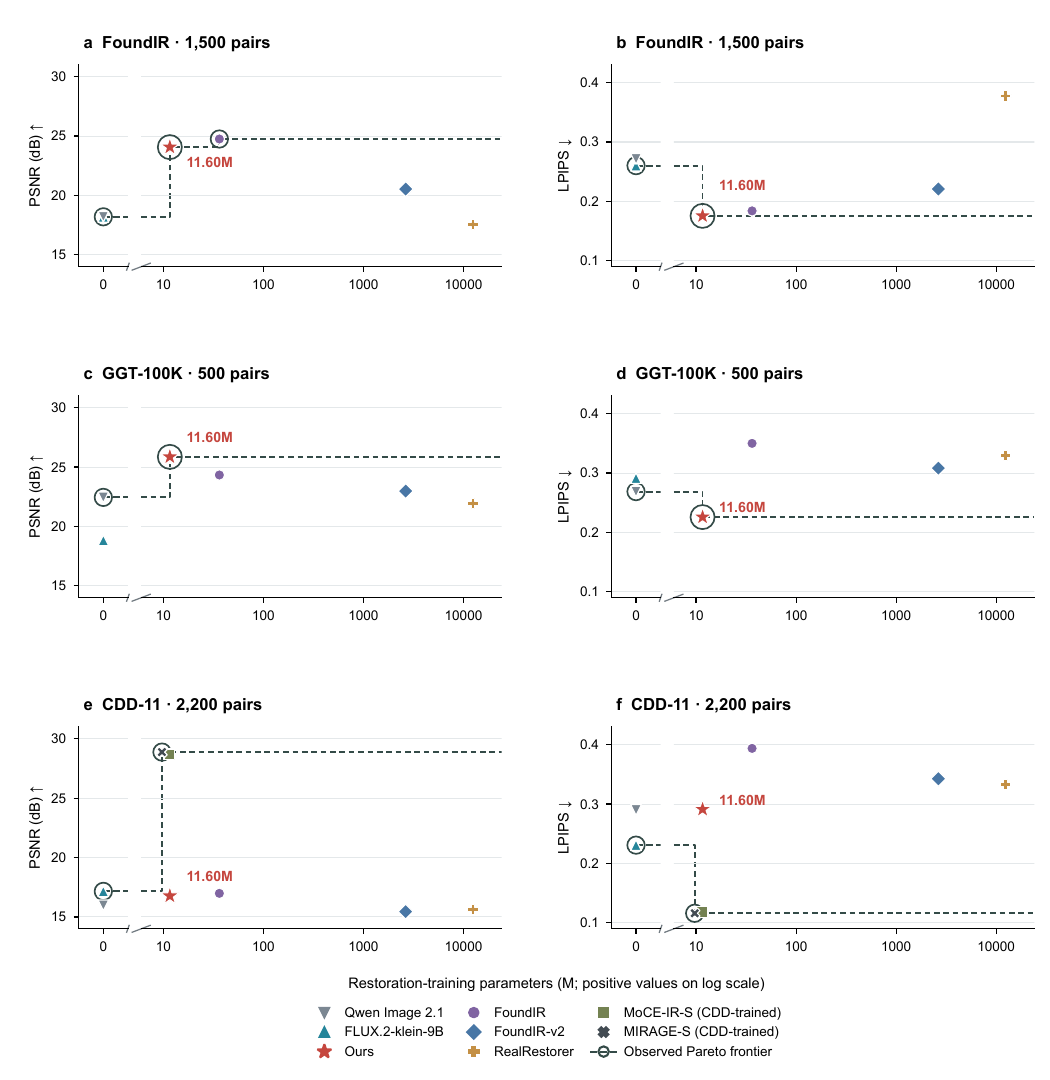}
\caption{\textbf{Parameter--quality frontiers on all three datasets.} Rows show FoundIR, GGT-100K, and CDD-11; columns show PSNR and LPIPS. Counts include trainable restoration-network parameters and exclude frozen weights. Zero-training systems occupy a separate column. Rings mark nondominated points; dashed steps give the best observed score within each parameter budget. CDD-11-trained reference models are identified in the legend.}
\label{fig:parameter-quality-expanded}
\label{fig:parameter-quality-cdd11}
\end{figure*}

We count parameters trained in the restoration network, excluding frozen pretrained components. For staged training, we use the maximum trainable restoration-network count. Table~\ref{tab:parameter-counts} lists the evaluated systems; Figure~\ref{fig:parameter-quality-expanded} uses their complete-dataset mean scores.

\begin{table}[!tb]
\centering
\small
\setlength{\tabcolsep}{4pt}
\begin{tabular}{llc}
\toprule
Method & Trained component & Params (M)\\
\midrule
Qwen Image 2.1~\cite{wu2025qwenimage} & None for restoration & 0\\
FLUX.2-klein-9B~\cite{bfl2025flux2} & None for restoration & 0\\
Ours & Complete adapter & 11.60\\
FoundIR~\cite{li2025foundir} & Restoration network & 36.26\\
FoundIR-v2~\cite{chen2026foundirv2} & UNet + added modules & 2,641.17\\
RealRestorer+~\cite{yang2026realrestorer} & Stage-one DiT & 12,438.03\\
\midrule
MIRAGE-S~\cite{ren2026efficient} & CDD-trained network & 9.68\\
MoCE-IR-S~\cite{zamfir2025complexity} & CDD-trained network & 11.48\\
\bottomrule
\end{tabular}
\caption{\textbf{Trainable restoration-model parameters.} Frozen backbones are excluded; these counts measure the adaptation budget rather than total inference model size. The final two rows are CDD-11-trained references.}
\label{tab:parameter-counts}
\end{table}

\paragraph{Compact shared conditioning.}
Our complete adapter contains 11,602,435 trainable parameters. Two untied recurrent blocks with the same observation projection and Connector would contain 15,806,470 parameters; sharing therefore reduces the adapter count by 26.6\% while retaining two condition updates. FoundIR counts its restoration network, excluding schedule buffers. FoundIR-v2 jointly trains the UNet and added conditioning modules. RealRestorer trains the DiT, including its native Connector, in its first stage; its VAE and text encoder remain frozen.

\paragraph{Performance at a fixed parameter budget.}
A method lies on a frontier if no comparator achieves an equal or better score with an equal or smaller trainable parameter count, with at least one strict improvement. Frontiers use unrounded counts and dataset means, separately maximizing PSNR and minimizing LPIPS. The staircase shows the best measured score available within each budget. Ours lies on both frontiers on FoundIR and GGT-100K. On CDD-11, the frontiers contain FLUX.2-klein-9B and the CDD-trained MIRAGE-S. Each point represents one evaluated checkpoint.

\begin{figure}[!tb]
\centering
\includegraphics[width=\columnwidth]{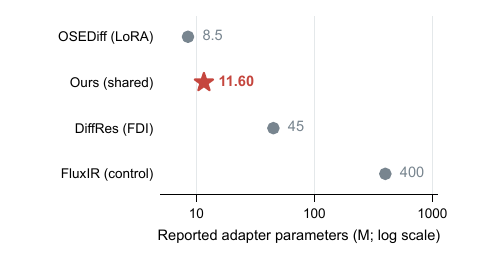}
\caption{\textbf{Reported adaptation costs.} OSEDiff~\cite{wu2024osediff}, ours, DiffRes~\cite{wang2025diffres}, and FluxIR~\cite{deng2025fluxir}. Counts refer to restoration adapters or LoRA layers and exclude frozen weights. DiffRes reports one FDI adapter.}
\label{fig:literature-adapter-cost}
\end{figure}

\paragraph{Comparison with adapter-based restoration.}
OSEDiff uses 8.5M LoRA parameters~\cite{wu2024osediff}; DiffRes reports 45M for one FDI adapter~\cite{wang2025diffres}; FluxIR uses a 400M control adapter for a frozen 12B FLUX model~\cite{deng2025fluxir}. Our 11.60M adapter is in the same compact regime as LoRA-based restoration and uses 74.2\% and 97.1\% fewer parameters than the latter two adapters. Figure~\ref{fig:literature-adapter-cost} compares these reported costs; their performance scores use different benchmarks and are not pooled.

\onecolumn
\section{Restoration prompts}
\label{sec:restoration-prompts}
The main model uses generic and category prompts equally during training; its main evaluations use only the generic prompt, without degradation labels. Category-assisted inference is reported separately in Appendix~\ref{sec:prompt-appendix}. The text below reproduces the instructions and category descriptions used by the training and evaluation implementations.

\paragraph{Generic restoration instruction.}
\label{sec:generic-prompt}
Restore the input image. Remove only degradations visible in the image. Recover natural detail while preserving the original scene, geometry, objects, text, colors, lighting, and already-clean regions. Do not invent content or apply corrections to degradations that are not present.

\paragraph{Category prompt.}
The category prompt consists of the complete generic instruction above, followed by a newline and the following suffix:
\begin{quote}
\texttt{Degradation category: }\textit{\{category description\}}\texttt{.}
\end{quote}
The placeholder is replaced by the exact description listed below. For example, a FoundIR blur-and-noise image receives the suffix ``Degradation category: blur and image noise.'' Labels come from dataset annotations. CDD-11 descriptions are used only for category-assisted evaluation; CDD-11 is not used for training.

\medskip
\noindent\begin{minipage}[t]{0.49\textwidth}
\small
\textbf{FoundIR category descriptions}\par\smallskip
\begin{tabular}{@{}p{0.27\linewidth}p{0.66\linewidth}@{}}
\toprule
Category & Exact description \\
\midrule
Blur & blur \\
Blur + noise & blur and image noise \\
Blur + JPEG & blur and JPEG compression artifacts \\
Blur + noise + JPEG & blur, image noise, and JPEG compression artifacts \\
Noise & image noise \\
JPEG & JPEG compression artifacts \\
Noise + JPEG & image noise and JPEG compression artifacts \\
Haze & haze \\
Low light + haze & low-light degradation and haze \\
Rain & rain streaks \\
Raindrop & raindrops on the lens or window \\
Night rain & rain degradation in a nighttime scene \\
Rain + haze & rain streaks and haze \\
Low light & low-light degradation \\
Low light + blur & low-light degradation and blur \\
Low light + noise & low-light degradation and image noise \\
Low light + JPEG & low-light degradation and JPEG compression artifacts \\
Low light + blur + noise & low-light degradation, blur, and image noise \\
Low light + blur + JPEG & low-light degradation, blur, and JPEG compression artifacts \\
Low light + noise + JPEG & low-light degradation, image noise, and JPEG compression artifacts \\
\bottomrule
\end{tabular}
\end{minipage}\hfill
\begin{minipage}[t]{0.49\textwidth}
\small
\textbf{GGT-100K category descriptions}\par\smallskip
\begin{tabular}{@{}p{0.27\linewidth}p{0.66\linewidth}@{}}
\toprule
Category & Exact description \\
\midrule
General mix & mixed degradations \\
Haze & haze \\
Low light & low-light degradation \\
Old photo & old-photo degradation \\
Rain & rain streaks \\
Snow & falling-snow artifacts \\
\bottomrule
\end{tabular}

\medskip
\textbf{CDD-11 category descriptions (evaluation only)}\par\smallskip
\begin{tabular}{@{}p{0.27\linewidth}p{0.66\linewidth}@{}}
\toprule
Category & Exact description \\
\midrule
Haze & haze \\
Rain & rain streaks \\
Snow & falling-snow artifacts \\
Haze + rain & haze and rain streaks \\
Haze + snow & haze and falling-snow artifacts \\
\bottomrule
\end{tabular}
\end{minipage}
\clearpage

\onecolumn
\captionsetup{hypcap=false}
\begin{figure}[p]
\section{Extended qualitative comparisons}
\label{sec:qualitative-api}
Twelve selected examples cover FoundIR, GGT-100K, and CDD-11. Orange boxes mark identical crops; appearance is unchanged. Ours uses the final 50k checkpoint and eight sampling steps. Public comparators follow Appendix~\ref{sec:three-set-tables}. Qwen Image 3 Pro and GPT Image 2.6 (service label) are shown on available examples with generic restoration prompts.

\begin{center}
\begin{minipage}{\textwidth}
\centering
\includegraphics[width=0.90\linewidth,height=0.72\textheight,keepaspectratio]{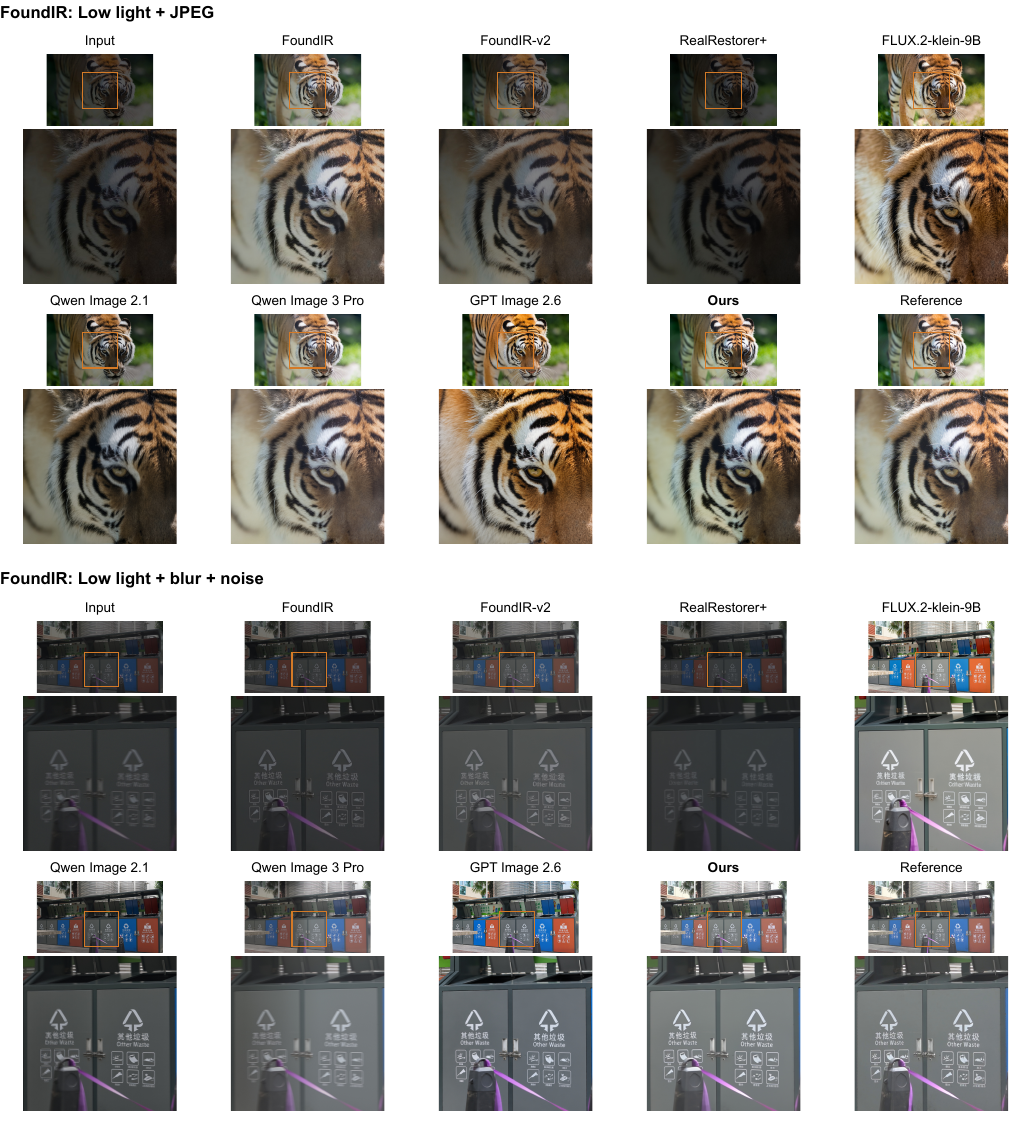}
\captionof{figure}{\textbf{Low light with JPEG artifacts or blur and noise.} The same full frames and crop coordinates are shown for all methods.}
\label{fig:extended-comparison-1}
\label{fig:qualitative-api-supp}
\end{minipage}
\end{center}
\end{figure}

\clearpage
\begin{center}
\begin{minipage}{\textwidth}
\centering
\includegraphics[width=\textwidth]{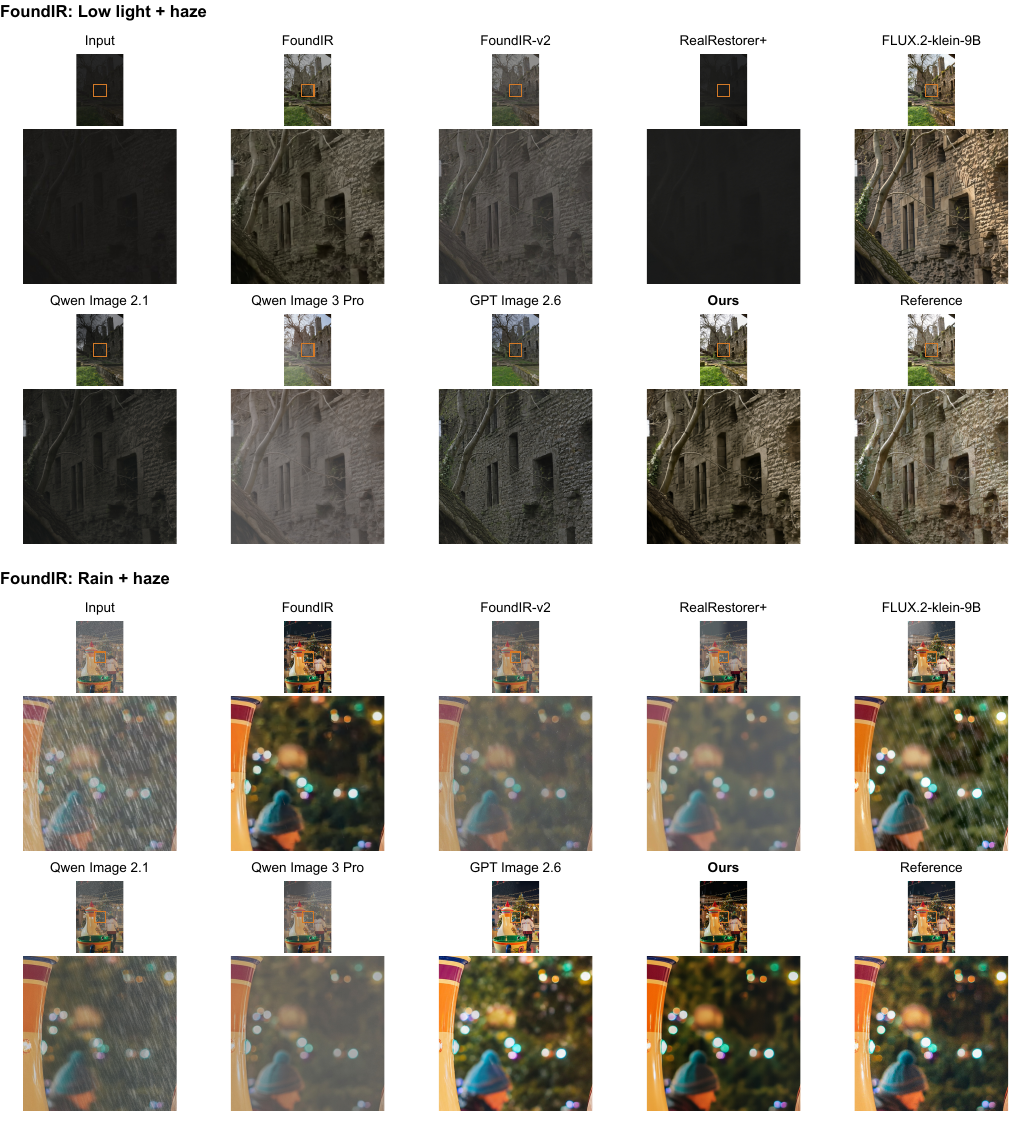}
\captionof{figure}{\textbf{Low light with haze, and rain with haze.} The details expose differences in reference fidelity and residual degradation.}
\label{fig:extended-comparison-2}
\end{minipage}
\end{center}

\clearpage
\begin{center}
\begin{minipage}{\textwidth}
\centering
\includegraphics[width=\textwidth]{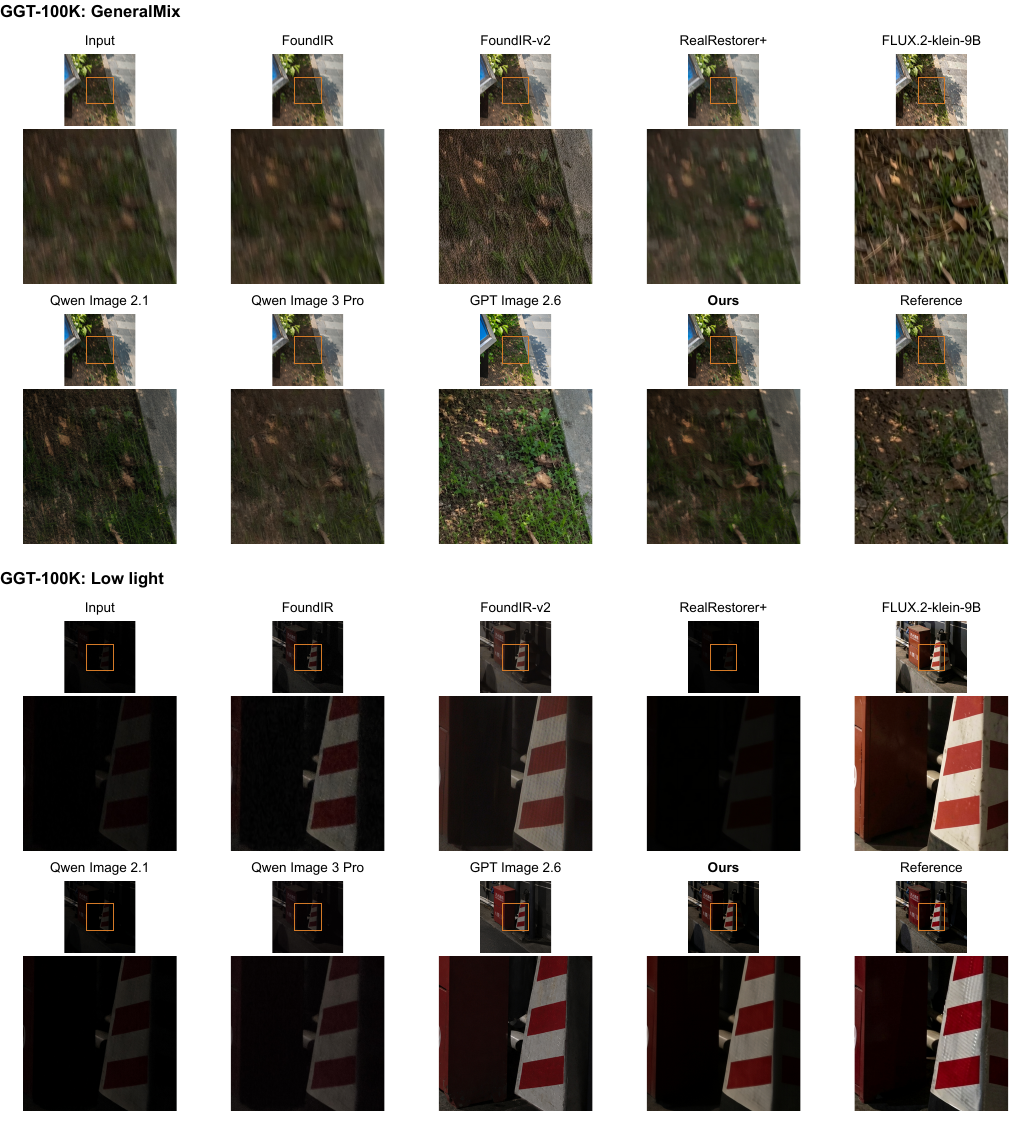}
\captionof{figure}{\textbf{General mixed degradation and low light.} Full-frame context accompanies each matched detail crop.}
\label{fig:extended-comparison-3}
\end{minipage}
\end{center}

\clearpage
\begin{center}
\begin{minipage}{\textwidth}
\centering
\includegraphics[width=\textwidth]{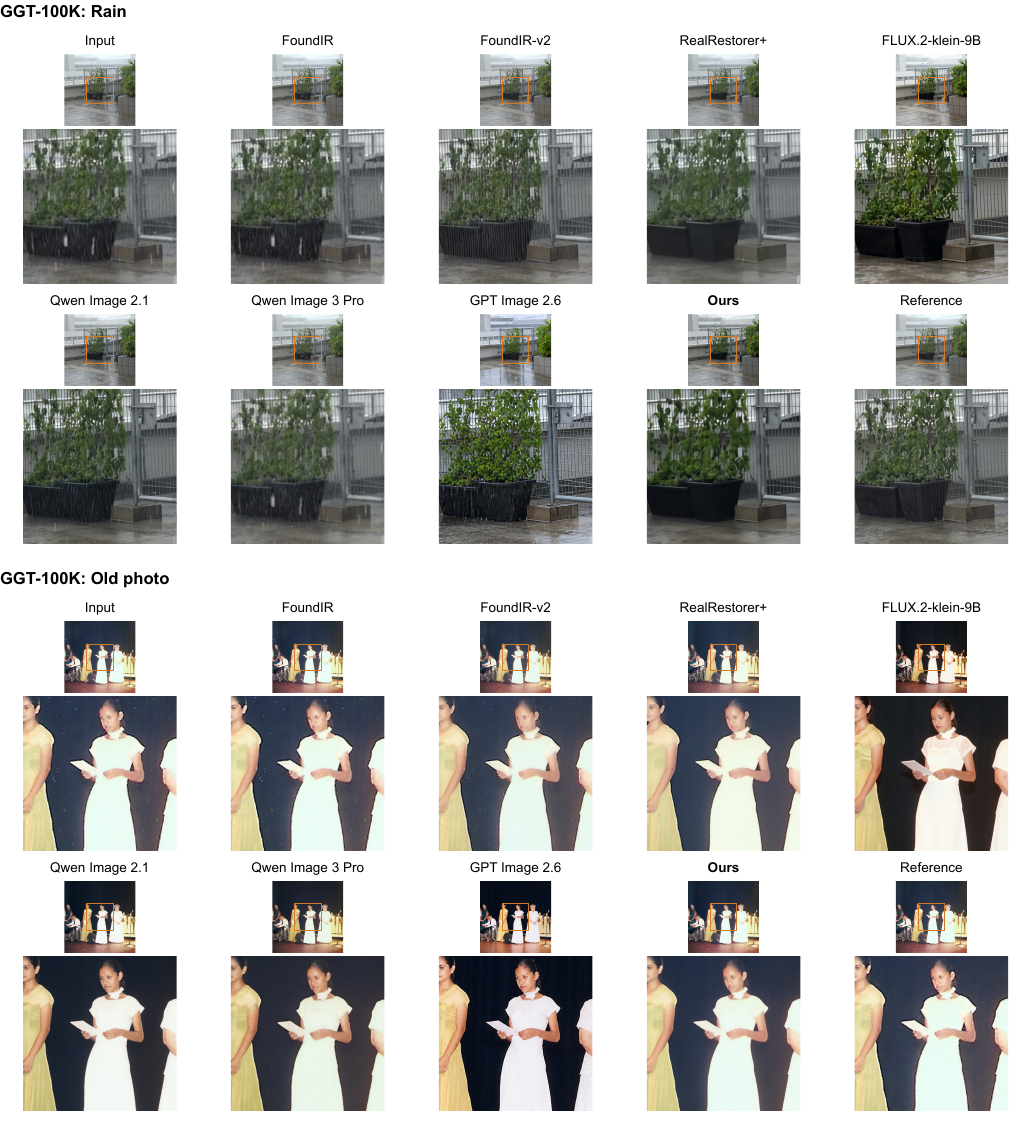}
\captionof{figure}{\textbf{Rain removal and old-photograph restoration.} The reference permits inspection of rain residue, texture, and color changes.}
\label{fig:extended-comparison-4}
\end{minipage}
\end{center}

\clearpage
\begin{center}
\begin{minipage}{\textwidth}
\centering
\includegraphics[width=\textwidth]{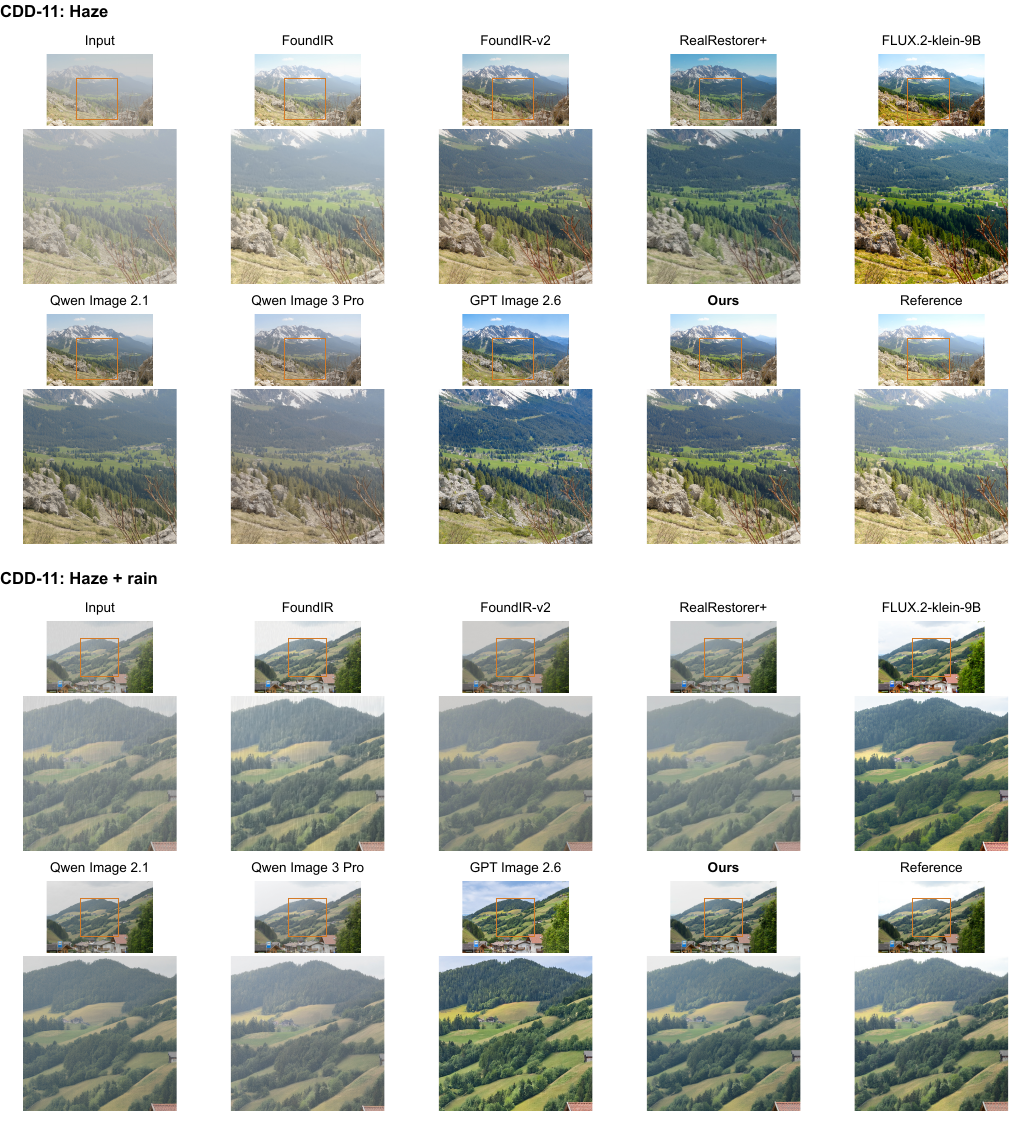}
\captionof{figure}{\textbf{Haze and haze with rain.} Public restoration models and image-editing systems are compared on identical inputs.}
\label{fig:extended-comparison-5}
\end{minipage}
\end{center}

\clearpage
\begin{center}
\begin{minipage}{\textwidth}
\centering
\includegraphics[width=\textwidth]{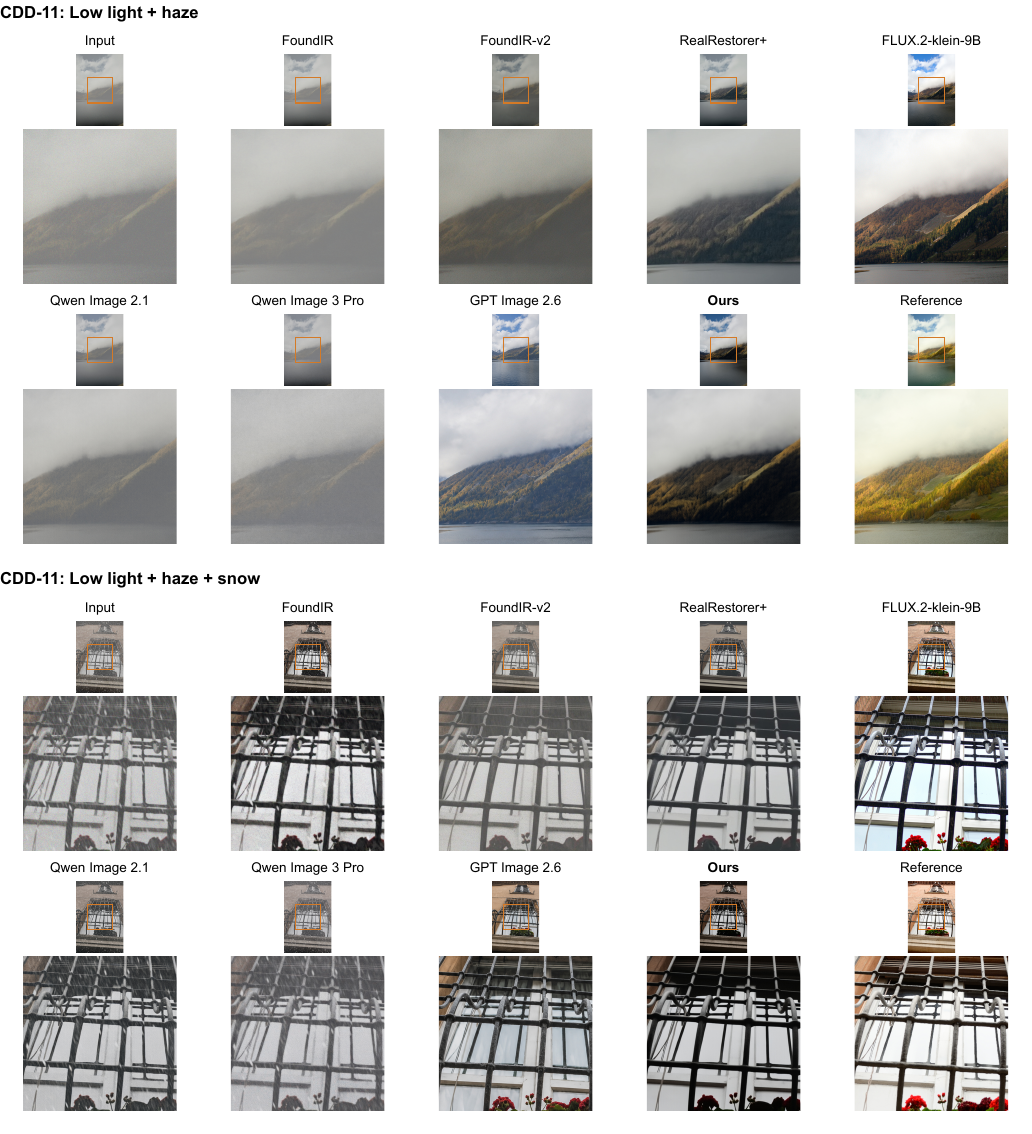}
\captionof{figure}{\textbf{Low light with haze, and low light with haze and snow.} These mixed-degradation cases show both restoration differences and remaining limitations.}
\label{fig:extended-comparison-6}
\end{minipage}
\end{center}

\end{document}